\documentclass{article}
\usepackage{arxiv}

\usepackage[utf8]{inputenc} 
\usepackage[T1]{fontenc}    
\usepackage{hyperref}       
\usepackage{url}            
\usepackage{booktabs}       
\usepackage{amsfonts}       
\usepackage{nicefrac}       
\usepackage{microtype}      
\usepackage{lipsum}		
\usepackage{graphicx}
\usepackage{natbib}
\usepackage{doi}
\usepackage{graphicx}

\usepackage{amsmath,amsfonts,bm}

\def\eqref#1{equation~\ref{#1}}

\def\1{\bm{1}}

\DeclareMathAlphabet{\mathsfit}{\encodingdefault}{\sfdefault}{m}{sl}
\SetMathAlphabet{\mathsfit}{bold}{\encodingdefault}{\sfdefault}{bx}{n}

\DeclareMathOperator{\Tr}{Tr}

\usepackage{hyperref}
\usepackage{url}
\usepackage{amsmath}
\usepackage{amsthm, amssymb}
\usepackage{amssymb,latexsym,graphicx,array,float}
\usepackage{algorithm, algorithmic}
\usepackage{amsfonts}
\usepackage{tabularx}
\usepackage{wrapfig}
\usepackage{subcaption}
\usepackage{booktabs}
\usepackage{longtable}
\usepackage{multirow}

\newtheorem{theorem}{Theorem}
\newtheorem{lemma}{Lemma}
\newtheorem{proposition}{Proposition}

\newtheorem{definition}{Definition}

\newtheorem{assumption}{Assumption}

\newcommand{\methodname}{\textsc{GLIDE}}
\newcommand{\gam}{\gamma}
\newcommand{\llie}{\lambda_{\mathrm{Lie}}}
\newcommand{\lspa}{\lambda_{\mathrm{sp}}}

\title{Representations + Lie Algebra = Explanations}
\date{} 					

\author{ \href{https://orcid.org/0000-0002-7498-2778}{\includegraphics[scale=0.06]{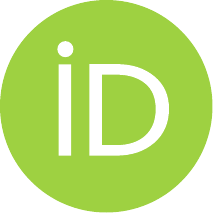}\hspace{1mm}Callie N. ~Sardina} \\
	Department of Computer Science\\
	University of California, Santa Barbara\\
	Santa Barbara, CA 93106 \\
	\texttt{calliesardina@ucsb.edu} \\
	\And
	\href{https://orcid.org/0000-0002-1997-7140}{\includegraphics[scale=0.06]{orcid.pdf}\hspace{1mm}Ambuj K.~Singh} \\
	Department of Computer Science\\
	University of California, Santa Barbara\\
	Santa Barbara, CA 93106 \\
	\texttt{ambuj@ucsb.edu} \\
}

\begin{document}
\maketitle

\begin{abstract}
    Graph Neural Networks (GNNs) are powerful yet remain `black box' models, and their use in high-stakes domains requires explanation methods that are both mathematically principled and semantically faithful. Existing factual explainers identify influential subgraphs via discrete combinatorial search, while counterfactual methods perturb the latent embedding without geometric constraints, frequently producing out-of-distribution (OOD) artifacts that are infeasible or structurally invalid. We address both limitations by framing GNN reasoning as symmetry transformation on a learned latent manifold. We introduce GLIDE: Graph LIe Decomposition Explainer. We model the GNN latent space as a smooth manifold acted upon by a continuous Lie group $G$, and we learn a basis $\{A_k\}$ for the associated Lie algebra $\mathfrak{g}$. Factual explanations correspond to the factual flows $\{\exp(X)\cdot z : X\in\mathfrak{h}_z\}$, generated by the subspace $\mathfrak{h}_z\subset\mathfrak{g}$ of directions that preserve the predicted class to first order. Counterfactual explanations are transverse flows generated by the complement $\mathfrak{m}$, which traverse the decision boundary along the shortest algebraic path. We show that this decomposition is reductive, guarantee that all generated trajectories remain within a bounded neighborhood of latent space, establish that orthogonal generator bases produce locally independent counterfactual directions, and show that winner-take-all sparsity recovers the unique minimal-norm counterfactual generator. Empirical evaluation on synthetic (BA-2Motifs) and biochemical (MUTAG, PROTEINS, NCI1, AIDS) benchmarks demonstrates that our framework achieves high-quality factual and counterfactual explanations with strict latent proximity, outperforming all baseline methods.
\end{abstract}


\section{Introduction}
\label{sec:intro}

Graph Neural Networks (GNNs) have demonstrated strong performance on non-Euclidean, relational data, achieving state-of-the-art results in drug discovery~\citep{jiang2012could, luong2024application, Xiong2020PushingTB}, molecular simulation~\citep{reiser2022graphneuralnetworksmaterials,sanchezgonzalez2020learningsimulatecomplexphysics}, social network analysis~\citep{Amelkin2017Polar,Bogdanov_2013}, and neuroscience~\citep{bullmore2009complex,Cui_2023,lin2022mindreaderreconstructingcomplex}. 
However, the ``black box'' nature of GNNs limits deployment in high-stakes domains where interpretability is needed for trustworthiness and domain validation of the reasoning underlying the GNN's prediction.  

The explainable AI (XAI) literature contains two complementary, but currently disjoint, paradigms. Factual explainers identify a minimal subgraph that is most influential for the model's prediction
\citep{luo2020parameterizedexplainergraphneural,miao2022interpretablegeneralizablegraphlearning,seo2024interpretableprototypebasedgraphinformation,ying2019gnnexplainergeneratingexplanationsgraph, yuan2021explainabilitygraphneuralnetworks}. Counterfactual explainers complement this by seeking a minimally perturbed graph for which the model's prediction changes~\citep{chen2023d4explainerindistributiongnnexplanations,kosan2022globalcounterfactualexplainergraph,lucic2022cfgnnexplainercounterfactualexplanationsgraph, ma2022cleargenerativecounterfactualexplanations}. The main challenge here is proximity. Existing methods frequently produce invalid out-of-distribution (OOD) artifacts; interpretable counterfactuals must reside strictly on the data manifold.

A challenge shared by both factual and counterfactual paradigms is how to enforce and interpret geometric structure on the latent space $\mathcal{Z}$ that is simultaneously (i) compatible with the classifier's decision boundary, (ii) rich enough to express both label-preserving and label-altering transformations, and (iii) closed under composition such that multi-step reasoning remains on the manifold. Three concrete gaps in existing methods illustrate why current approaches fall short. First, subgraph selectors (\citep{ying2019gnnexplainergeneratingexplanationsgraph, luo2020parameterizedexplainergraphneural, miao2022interpretablegeneralizablegraphlearning, seo2024interpretableprototypebasedgraphinformation}) return one representative structure per instance, with no native object for the full, continuously-varying set of structures that would receive the same label. Second, counterfactual generators (\citep{ma2022cleargenerativecounterfactualexplanations, chen2023d4explainerindistributiongnnexplanations, kosan2022globalcounterfactualexplainergraph}) enforce proximity only as a soft penalty inside a VAE/diffusion/random-walk objective, with no closed-form bound relating the transformation's parameters to the resulting latent displacement. Third, margin-based reasoning more broadly gives a scalar distance to the boundary but no notion of a minimal, non-redundant direction. 

Lie groups satisfy (i)--(iii) by construction. A Lie group $G$ acting smoothly on $\mathcal{Z}$ gives a group of differentiable, invertible transformations whose infinitesimal generators (elements of the associated Lie algebra $\mathfrak{g}$) provide a linear, global basis system for reasoning about motion in $\mathcal{Z}$. At each embedding $z$, the classifier induces a decomposition of the Lie algebra. The generators that leave the classification margin unchanged to first order form a codimension-one subspace $\mathfrak{h}_z=\ker\ell_z\subset\mathfrak{g}$, the factual subspace. Its Frobenius-orthogonal complement $\mathfrak{m}_z$ is the single direction that moves $z$ across the decision boundary. This decomposition is precisely what makes a minimal, non-redundant crossing direction well-posed (Proposition~\ref{thm:reductive}), where scalar margins alone cannot. Since the transformation is parameterized via the matrix exponential, composing these flows admits an explicit bound relating generator norm and coefficient magnitude directly to displacement in latent space (Theorem~\ref{thm:proximity_bound}). These guarantees require a differentiable group structure on $\mathcal{Z}$, illustrating the need for the Lie-theoretic framework to provide solutions to each of these classical limitations.

\methodname{} unifies factual subgraph identification and geometrically valid counterfactual traversal under a Lie-algebraic framework by modeling the GNN latent space as a manifold with a continuous Lie group action $G$. The Lie algebra decomposes as $\mathfrak{g}=\mathfrak{h}_z\oplus\mathfrak{m}_z$. The factual subspace $\mathfrak{h}_z=\ker\ell_z$ contains the generators that preserve the classifier’s margin to first order. Counterfactuals arise from the orthogonal complement $\mathfrak{m}_z = \mathfrak{g} \ominus \mathfrak{h}_z$, whose flows transverse the decision boundary. Generated via the exponential map $\exp: \mathfrak{g} \to G$, these trajectories are differentiable, invertible, and intrinsically latent-displacement-constrained.
We establish a formal theoretical foundation for our approach. We show that the factual subspace has codimension one (Proposition~\ref{prop:lie-stabilizer}), so that group elements factor locally into a factual and a counterfactual move
(Section \ref{sec:decomposition}), and we characterize the adjoint regularization that enforces the reductive structure of this factorization (Proposition~\ref{prop:adjoint}). We relate factual flows to the level sets of the classifier (Theorem~\ref{thm:foliation}) and bound the latent displacement of Lie trajectories, both for fixed generators and along training (Theorems~\ref{thm:proximity_bound} and~\ref{thm:dynamic_proximity}). We show that orthogonal generators yield locally independent counterfactual directions (Proposition~\ref{prop:independence}), and we give the minimal-displacement single-generator counterfactual in closed form (Theorem~\ref{thm:sparsity}). Finally, we
give a spectral argument that factual learning precedes counterfactual learning (Theorem~\ref{thm:phase_ordering}). Our primary contributions are as follows:

\begin{itemize}
  \item [(1)] \textbf{\methodname, a symmetry-theoretic GNN explainer.} We model factual and counterfactual reasoning as continuous symmetry transformations on a learned Lie group manifold, achieving state-of-the-art performance among baselines.

  \item [(2)] \textbf{Factual/counterfactual disentanglement.} We show that the factual subspace $\mathfrak h_z$ and its complement $\mathfrak m_z$ satisfy the reductive condition $[\mathfrak h_z,\mathfrak m_z]\subseteq\mathfrak m_z$ under adjoint regularization, yielding a clean separation of invariant and variant reasoning directions.

  \item [(3)] \textbf{Latent displacement guarantees.} We derive explicit bounds ensuring that Lie-generated counterfactuals remain in a close latent neighborhood.

  \item [(4)] \textbf{Sparsity and minimality.} We show that temperature-scaled winner-take-all sparsity over orthogonal generators recovers the unique minimal-norm counterfactual transformation, grounding conciseness in an algebraic optimality principle.
\end{itemize}

\section{Related Work}
\label{sec:related_work}

\textbf{Factual GNN explainability.}
Post-hoc methods such as GNNExplainer~\citep{ying2019gnnexplainergeneratingexplanationsgraph} and PGExplainer~\citep{luo2020parameterizedexplainergraphneural} train separate masks on a frozen GNN to maximize mutual information between a subgraph and the model prediction. Ante-hoc methods such as GSAT~\citep{miao2022interpretablegeneralizablegraphlearning} and PGIB~\citep{seo2024interpretableprototypebasedgraphinformation} incorporate information-theoretic bottlenecks directly into GNN training. None of these methods also supply counterfactual reasoning; \methodname{} subsumes factual explanation as the stabilizer orbit and supplies the counterfactual complement in a unified model.

\textbf{Counterfactual GNN explainability.}
GCFExplainer~\citep{kosan2022globalcounterfactualexplainergraph} and COMRECGC~\citep{fournier2025comrecgcglobalgraphcounterfactual} use importance-weighted random walks to generate global counterfactuals. CLEAR~\citep{ma2022cleargenerativecounterfactualexplanations} decouples counterfactual generation into a VAE-based latent traversal; and D4Explainer~\citep{chen2023d4explainerindistributiongnnexplanations} uses diffusion. These methods do not guarantee that the traversed latent path corresponds to a valid graph. \methodname{} instead operates in latent space with an explicit bound on latent displacement.

\textbf{Symmetry and equivariance in graph learning.}
Equivariant GNNs such as SE(3)-Transformers \citep{fuchs2020se3transformers3drototranslationequivariant} and E(n)-GNNs \citep{satorras2022enequivariantgraphneural} hard-code physical symmetries to achieve invariance by design, but do not identify which symmetry drives the decision. We recover symmetry generators from the latent space during training instead of as inductive bias.

\textbf{Symmetry discovery via Lie algebra parameterization.}
Augerino~\citep{benton2020learninginvariancesneuralnetworks} learns augmentation policies as linear combinations of Lie algebra bases, while LieGAN~\citep{yang2023generativeadversarialsymmetrydiscovery} and SymmetryGAN~\citep{Desai_2022} use adversarial training to discover label-preserving symmetries. LieGG~\citep{moskalev2023lieggstudyinglearnedlie} extracts Lie bases from discriminator polarization matrices, and LaLiGAN~\citep{yang2024latentspacesymmetrydiscovery} extends this to nonlinear symmetries via latent linearization. \citep{dehmamy2021automaticsymmetrydiscoverylie} enforce discovered symmetries via weight sharing, and \citep{romero2023learningpartialequivariancesdata} learn task-relevant partial equivariances. A novelty of our work is supervised disentanglement. Whereas existing methods recover a single symmetry, we partition the algebra into label-preserving and label-altering components, a theoretically grounded (Proposition~\ref{thm:reductive}) and necessary decomposition for explainability. For these detailed comparisons, please see Appendix \ref{Appdx: Lie related work}.

\section{Theory}
\label{sec:theory}

We develop a Lie-algebraic framework where factual and counterfactual explanations are geometric objects. Background on Lie groups/ algebras is in Appendix~\ref{Appdx: Lie background}; Appendix \ref{Appdx: notation} lists all notation.

\subsection{Lie-Theoretic Understanding of Explanation}
\label{sec:stabilizer}

Let $G$ be a Lie group acting smoothly on the latent space $\mathcal Z\subseteq\mathbb R^D$, with Lie algebra $\mathfrak g$. For a given embedding $z$, let $c=\hat y(z)$ and define the classification margin $y(z)=[h_\phi(z)]_c- \max_{c'\neq c}[h_\phi(z)]_{c'}$. We assume that $y$ is differentiable at $z$ and define $\ell_z:\mathfrak g\rightarrow\mathbb R, \text{and } \ell_z(A)=\nabla_z y(z)^\top Az$.

\begin{definition}[Label-Preserving Set and Factual Subspace]
\label{def:stabilizer}
The pointwise label-preserving set of $z$ is $H_z=\{g\in G:\hat y(g\cdot z)=\hat y(z)\}$.
The margin level set through the identity is $L_z=\{g\in G:y(g\cdot z)=y(z)\}$.
Provided $\ell_z\neq 0$, the factual tangent subspace is
\begin{equation}
\mathfrak h_z:=\ker\ell_z
=
\{A\in\mathfrak g:
\nabla_z y(z)^\top Az=0\}.
\label{eq:factual_subspace}
\end{equation}
\end{definition}

The set $H_z$ consists of transformations that preserve the predicted label of the given sample input. Membership is evaluated at $z$ and does not impose closure under composition or inversion. At a strict-margin point, $H_z$ contains an open neighborhood of the identity and is therefore not generally a subgroup of $G$. We consequently do not associate a Lie subgroup or stabilizer group with $H_z$.
Instead, the relevant geometric object is the margin level set $L_z$. Define $F_z(g)=y(g\cdot z)-y(z)$. Its differential at the identity is $dF_z(e)[A] = \nabla_z y(z)^\top Az = \ell_z(A)$.
Whenever $\ell_z\neq 0$, the regular value theorem establishes that $L_z$ is locally a codimension-one submanifold of $G$ through $e$. Its tangent space at the identity is precisely $T_eL_z=\ker\ell_z=\mathfrak h_z$.
Thus, $\mathfrak h_z$ characterizes the infinitesimal first-order margin-preserving directions, independently of whether $H_z$ has any group structure.

\subsubsection{Factual Explanation}

A factual explanation identifies the latent directions along which an embedding can be perturbed while preserving its classification margin to first order.

\begin{definition}[Factual Explanation]
\label{def:factual_explanation}
The factual subspace of $z$ is the margin-tangent space $\mathfrak h_z=\ker\ell_z$ defined in
Definition~\ref{def:stabilizer}. Let $\mathfrak h_z^{\mathrm{fact}}\subseteq\mathfrak h_z$ denote the learned factual generator span, subject to the tangency and algebraic regularity conditions described in Section~\ref{sec:decomposition}.
For a sufficiently small neighborhood of the identity, the corresponding factual flows are
\begin{equation}
\mathcal O_z^{\mathrm{fact}}
=
\left\{
\exp(X_{\mathrm{fact}})\cdot z:
X_{\mathrm{fact}}\in\mathfrak h_z^{\mathrm{fact}},
\ \|X_{\mathrm{fact}}\|<\varepsilon
\right\}.
\label{eq:factual_orbit}
\end{equation}
These flows are first-order margin-preserving. The saliency distribution $s_k= \left\|\nabla_X t_{f,k}\right\|_2,$ yields the input-space explanation, with the dominant factual generator selected by $k^*=\arg\max_k s_k$.
\end{definition}

This formulation generalizes classical mutual-information approaches, which identify a single explanatory subgraph $\mathcal G_{\mathrm{Sub}}^*$ \citep{miao2022interpretablegeneralizablegraphlearning, seo2024interpretableprototypebasedgraphinformation, yuan2021explainabilitygraphneuralnetworks}. Rather than identifying only one representative explanation, GLIDE characterizes a family of latent factual directions associated with the prediction. The learned factual flows parameterize a local subset of the margin-level-set leaf, rather than necessarily covering the entire leaf.

\begin{proposition}[Factual Tangent Subspace]
\label{prop:lie-stabilizer}
Suppose $\ell_z\neq0$ and $y$ is twice continuously differentiable in a neighborhood of $z$. Then: (i) The factual tangent subspace $\mathfrak h_z=\ker\ell_z$ has codimension one: $\dim\mathfrak h_z=\dim\mathfrak g-1$; (ii) Every $A\in\mathfrak h_z$ induces a first-order tangent displacement: $Az\in\ker\nabla_z y(z)^\top$; and (iii) For $X\in\mathfrak h_z$, the induced exponential transformation satisfies $y(\exp(X)\cdot z)-y(z)=O(\|X\|^2)$. Conversely, for every nonzero $X\in\mathfrak m_z=\mathfrak h_z^\perp$, $y(\exp(tX)\cdot z)-y(z) = t\ell_z(X)+O(t^2), \text{with } \ell_z(X)\neq0$.
\end{proposition}

Proposition~\ref{prop:lie-stabilizer} establishes the first-order geometric distinction between factual and counterfactual directions. Factual directions are tangent to the margin level set, producing only second-order margin variation under sufficiently small exponential transformations. The orthogonal complement $\mathfrak m_z=\mathfrak h_z^\perp$ is one-dimensional and provides the unique transverse direction in the linear quotient $\mathfrak g/\mathfrak h_z$.
We note that first-order tangency does not imply exact margin preservation under arbitrary finite transformations. At a strict-margin point, sufficiently small factual transformations preserve the predicted class by continuity, although the margin itself may change at second order.
In all our experiments, $h_\phi$ is linear. Locally, when the competing class defining the margin is fixed, we have $\nabla_z y=w:=w_c-w_{c'}$, which is constant. In this setting, for $X\in\mathfrak h_z$, $y(\exp(X)z)-y(z) = w^\top(\exp(X)-I-X)z,$ making the second-order margin variation explicit.

\subsubsection{Counterfactual Explanation}

A counterfactual explanation seeks an embedding $z'\in\mathcal Z$ with $\hat y(z')\neq\hat y(z)$ while minimizing its latent displacement from $z$.

\begin{definition}[Counterfactual Explanation]
\label{def:counterfactual_explanation}
The counterfactual directions of $z$ are identified with the complementary subspace $\mathfrak m_z=\mathfrak h_z^\perp$. The corresponding transverse transformations are
\begin{equation}
\mathcal T_{y_{\mathrm{cf}}}(z)
=
\left\{
\exp(X_{\mathrm{cf}})\cdot z:
X_{\mathrm{cf}}\in\mathfrak m_z,\;
\hat y(\exp(X_{\mathrm{cf}})\cdot z)
=y_{\mathrm{cf}}
\right\}.
\end{equation}

Among the learned counterfactual transformations, the minimal-displacement explanation is $z^*= \exp(t_{k^*}A_{\mathrm{cf},k^*})\cdot z,$ where $k^*= \arg\min_k \left\| \exp(t_k A_{\mathrm{cf},k})\cdot z-z \right\|_2$.
Its input-space realization is given by the saliency distribution $s_k= \left\|\nabla_X t_{\mathrm{cf},k}\right\|_2,$ over the input features $X$.
\end{definition}

The counterfactual directions are identified with the one-dimensional linear quotient $\mathfrak g/\mathfrak h_z \cong\mathfrak m_z$.
Thus, factual and counterfactual transformations correspond to complementary components of the Lie-algebraic decomposition. Counterfactual transformations are generated through the exponential map along $\mathfrak m_z$, yielding smooth and invertible latent trajectories. Their latent Euclidean displacement is quantified by the bounds established in Theorem~\ref{thm:proximity_bound}.

\subsection{Factual and Counterfactual Decomposition}
\label{sec:decomposition}

\begin{figure}
    \centering
    \includegraphics[width=\linewidth]{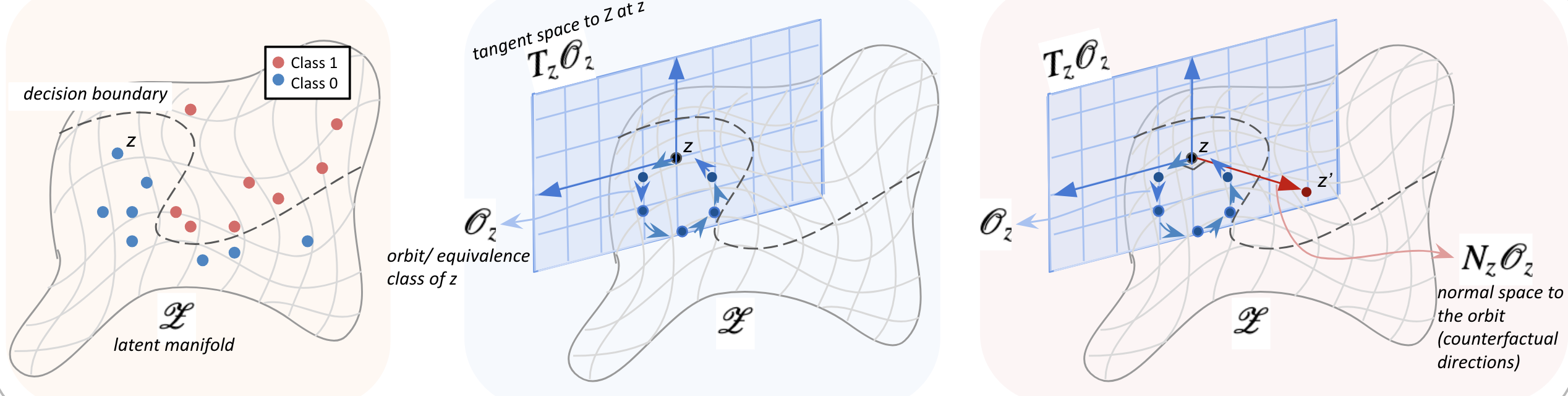}
    \caption{GLIDE latent space. Left Panel (Latent Manifold): latent space $\mathcal{Z}$ with graph embeddings, of Class 0 (blue) and Class 1 (red) separated by a dashed decision boundary. Middle Panel (Factual Tangent Space): the tangent space $T_z \mathcal{O}_z$ at a given latent point $z$, with label-preserving factual flows along the orbit $\mathcal{O}_z$ that stay within the equivalence class. Right Panel (Counterfactual Direction): the normal space $N_z \mathcal{O}_z$, showing trajectory to $z'$ across the decision boundary.}
    \label{fig: GLIDE latent}
\end{figure}

Definitions~\ref{def:factual_explanation} and \ref{def:counterfactual_explanation} establish the geometric notions of factual and counterfactual reasoning. Proposition~\ref{prop:lie-stabilizer} identifies the first-order margin-preserving directions with $\mathfrak h_z=\ker\ell_z$.

Since $\ell_z$ is a nonzero linear functional, $\mathfrak h_z$ is a codimension-one linear subspace of $\mathfrak g$. Its Frobenius-orthogonal complement therefore defines a unique one-dimensional transverse subspace:
\begin{equation}
\label{eq:lie-decomposition}
\mathfrak g=\mathfrak h_z\oplus\mathfrak m_z, \text{where } \mathfrak m_z:=\mathfrak h_z^\perp.
\end{equation}
The subspace $\mathfrak h_z$ contains the first-order margin-preserving directions, whereas $\mathfrak m_z$ contains the unique first-order margin-changing direction.

\begin{proposition}[Reductive Decomposition and Factored Group Action]
\label{thm:reductive}
Suppose the decomposition in Equation \ref{eq:lie-decomposition} satisfies the additional algebraic conditions
\begin{equation}
\label{eq:reductive-conditions}
[\mathfrak h_z,\mathfrak h_z]\subseteq\mathfrak h_z,
\qquad
[\mathfrak h_z,\mathfrak m_z]\subseteq\mathfrak m_z.
\end{equation}
Then $(\mathfrak g,\mathfrak h_z)$ is a reductive pair. Moreover, locally near the identity $e\in G$, every $g\in G$ admits a unique factorization
\begin{equation}
\label{eq:group-factorization}
g=
\exp(X_{\mathrm{fact}})
\exp(X_{\mathrm{cf}}),
\qquad
X_{\mathrm{fact}}\in\mathfrak h_z,\quad
X_{\mathrm{cf}}\in\mathfrak m_z.
\end{equation}
\end{proposition}

The factorization in Equation \ref{eq:group-factorization} follows locally from the inverse function theorem, while Equation \ref{eq:reductive-conditions} specifies the additional algebraic conditions defining a reductive pair. 
In GLIDE, the learned factual generator span is constrained to approximate the margin-tangent subspace, while bracket-closure and compatibility with the complementary subspace are encouraged through adjoint regularization $\mathcal L_{\mathrm{adj}}$ (Proposition~\ref{prop:adjoint}). When these conditions hold exactly, the decomposition is reductive and the local factorization is exact. For the learned model, the quality of this structure depends on the corresponding regularization.
The one-dimensional complement $\mathfrak m_z$ is identified through the learned generators, with its canonical basis selected using the singular value decomposition.

\section{Extended Theoretical Guarantees}
\label{sec: extended theory}

\begin{theorem}[Margin-Level-Set Foliation and Local Factual Flows]
\label{thm:foliation}

Let $\mathcal Z_y$ denote a region of latent space with predicted class $y$, and suppose the classification margin is continuously differentiable with $\nabla_z y(z)\neq0$ throughout the region.

\begin{enumerate}
    \item[(i)] \emph{Margin-level-set foliation.} The regular level sets of the margin $y$ define
    a smooth codimension-one foliation of the region. For a linear classification head with a locally fixed competing class, these leaves are parallel affine hyperplanes.

    \item[(ii)] \emph{Local factual parameterization.} If the evaluation map $\rho_z:A\mapsto Az$ is injective on $\mathfrak h_z$, then, for sufficiently small $\varepsilon>0$, the set $\mathcal O_y(z)= \left\{\exp(X)\cdot z: X\in\mathfrak h_z,\ \|X\|<\varepsilon \right\}$ is locally an embedded submanifold of dimension $\dim\mathfrak h_z$, passing through $z$ and tangent to the margin-level-set leaf at $z$. It constitutes a neighborhood of $z$ in that leaf only when $\dim\mathfrak g=D$.

    \item[(iii)] \emph{Decision-boundary crossing.} If $z$ has a strict classification margin and there exists $B\in\mathfrak g$ such that $\hat y(\exp(B)\cdot z)\neq\hat y(z)$, then the first point at which the continuous path $\alpha\mapsto\exp(\alpha B)\cdot z, \text{ where } \alpha\in[0,1],$ changes its predicted class lies on the decision boundary.
\end{enumerate}
\end{theorem}

Theorem~\ref{thm:foliation} distinguishes the complete margin-level-set foliation from the subset parameterized by the learned factual generators. Part (i) establishes the geometric foliation induced by the classifier margin. Part (ii) establishes that the learned factual directions parameterize a local embedded submanifold tangent to the corresponding leaf. This submanifold need not cover the entire leaf unless the generator action has sufficient dimensionality. Part (iii) establishes that a continuous counterfactual trajectory connecting different predicted classes must intersect the decision boundary.

Together, these results characterize factual explanations as local margin-tangent flows and counterfactual explanations as transverse transformations. The distinction between the full margin-level-set foliation and the learned factual orbit specifies the precise scope of the completeness guarantee.
Equation~\ref{eq:group-factorization} provides a local factorization of latent transformations into complementary components. The factual component is associated with first-order margin-tangent directions, whereas the counterfactual component acts along the one-dimensional transverse subspace $\mathfrak m_z\cong\mathfrak g/\mathfrak h_z$.

This decomposition provides the geometric foundation of GLIDE: factual and counterfactual explanations are represented through complementary components of a learned Lie-algebraic transformation, with the former constrained by margin tangency and the latter providing the transverse direction for changing the predicted class.

\subsection{Latent Displacement Bound}
\label{sec:proximity}

Lie group structure explicitly bounds OOD drift, a key issue in counterfactual explanation \citep{chen2024generatingindistributionproxygraphs, kosan2022globalcounterfactualexplainergraph, ma2022cleargenerativecounterfactualexplanations}. Theorem~\ref{thm:proximity_bound} gives a hard constraint on OOD drift.
The counterfactual move $z\mapsto\exp(B)z$ displaces $z$ by an amount controlled by the learned generators and coefficients. The following bound makes this explicit using the low-rank parameterization $A_k=U_kV_k^\top$ of Section \ref{sec:methods}.

For a square matrix $X$,  $\mu_2(X)=\lambda_{\max}\bigl(\tfrac12(X+X^\top)\bigr)$ is its logarithmic 2-norm, and let $g(x)=(e^x-1)/x$ with $g(0)=1$. Note that $g$ is increasing, $g(x)<1$ for $x<0$, and $\mu_2(X)\le\|X\|_2$.
 
\begin{theorem}[Latent Displacement Bound]
\label{thm:proximity_bound}
Let $A_k=U_kV_k^\top$ with $U_k,V_k\in\mathbb R^{D\times r}$ and $\|A_k\|_F\le M$ for all $k$, let $t\in\mathbb R^K$, and set $B=\sum_{k=1}^K t_kA_k$ and $z'=\exp(B)z$.
\begin{enumerate}
  \item[(i)] \emph{Worst case:} $\|z' - z\|_2 \leq \|z\|_2\bigl(e^{\|B\|_2}-1\bigr)\le\|z\|_2 \left( e^{M \|t\|_1} - 1 \right).$
  For tolerance $\delta > 0$, $\|z' - z\|_2 \leq \delta$ whenever $\|t\|_1 \leq \frac{1}{M}\log\!\left(1 + \frac{\delta}{\|z\|_2}\right)$.
  \item[(ii)] \emph{First-order form:} $\|z'-z\|_2\le g\bigl(\mu_2(B)\bigr)\,\|Bz\|_2$.
  \item[(iii)] \emph{Low-rank form:} Let $\tilde U=[\,t_1U_1,\dots,t_KU_K\,]$, $\tilde V=[\,V_1,\dots,V_K\,]\in\mathbb R^{D\times Kr}$ and $S=\tilde V^\top\tilde U\in\mathbb R^{Kr\times Kr}$. Then, exactly, $z'-z=\tilde U\,\varphi(S)\,\tilde V^\top z$ with $\varphi(S)=\sum_{n\ge0}\frac{S^n}{(n+1)!}=\int_0^1e^{sS}\,ds$, and $|z'-z\|_2\le g\bigl(\mu_2(S)\bigr)\,\|\tilde U\|_2\,\|\tilde V^\top z\|_2$.
\end{enumerate}
\end{theorem}
 
The proof is provided in Appendix~\ref{Appdx: proof of proximity bound}.
Bound (i) is general but grows exponentially with $\|B\|$, making it loose at realistic generator norms.
Bound (ii) scales the first-order displacement $\|Bz\|_2$ by a factor depending only on $\mu_2(B)$. For rotation-like generators ($\mu_2(B)=0$), this factor is 1.
Bound (iii) exploits the low-rank parameterization such that the exponential reduces to the $Kr\times Kr$ matrix $S$, whose nonzero eigenvalues match those of $B$, and only the component of $z$ in $\mathrm{span}(\tilde V)$ moves. When $\mu_2(S)<0$, the factor is below 1.
Bounds (ii) and (iii) depend on $\mu_2$ rather than generator norms and can therefore be substantially tighter. Table~\ref{tab:displacement-bounds} compares all three bounds against observed displacement. CF Proximity in Table~\ref{tab:counterfactual_results} is measured directly, independently of these bounds. Theorem~\ref{thm:dynamic_proximity} (Appendix~\ref{Appdx: thm proximity bound monotonically tightens}) describes the displacement and its bounds during training. Empirical validation is provided in Section \ref{sec:validation_proximity} and Figure~\ref{fig: ood}.

\section{Methods}
\label{sec:methods}

\begin{figure}[h!]
    \centering
    \includegraphics[width=0.97\linewidth]{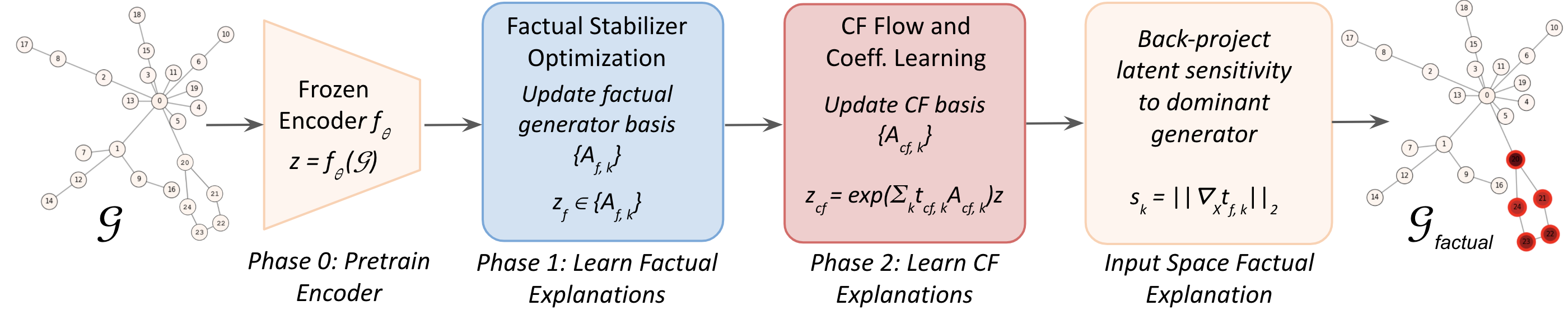}
    \caption{Phase 0 (Pretrain $f_{\theta}$): Encodes the input graph $\mathcal{G}$ via frozen GNN $f_\theta$ to yield the latent representation $z = f_\theta(\mathcal{G})$. Phase 1 (Factual Explanations): Optimizes the factual generator basis $\{A_{\text{f},k}\}$ to model label-stabilizing transformations ($z_f \in \{A_{\text{f},k}\}$). Phase 2 (CF Explanations): Computes counterfactual flows and learns coefficient via exponential mapping ($z_{\text{cf}} = \exp(\sum_k t_{\text{cf},k} A_{\text{cf},k}) z$) to update the counterfactual basis $\{A_{\text{cf},k}\}$. Input Space Factual Explanation: Back-projects latent sensitivities to the dominant generator, yielding subgraph saliency map ($\mathcal{G}_{\text{factual}}$).}
    \label{fig: GLIDE pipeline}
\end{figure}

\methodname{} decomposes the tangent space at latent state $z \in \mathcal{Z}$ as
$T_z \mathcal{Z} = T_z \mathcal{O}_z \oplus N_z \mathcal{O}_z,$
where $T_z \mathcal{O}_z$ is the factual tangent space (factual directions spanned by $\{A_{f,k} z\}$) and $N_z \mathcal{O}_z$ is the normal bundle (counterfactual directions spanned by $\{A_{cf,k} z\}$). Factual transformations move $z$ along the decision manifold, leaving predictions unchanged, and counterfactual transformations move $z$ across the decision boundary, changing the  class label, providing a complete geometric view of reasoning.
We depict the latent space decomposition in Figure \ref{fig: GLIDE latent}, and our pipeline diagram in Figure \ref{fig: GLIDE pipeline}.

\subsection{Symmetry-Theoretic Latent Space Low-Rank Parameterization}

Let $f_\theta: \mathcal{G} \to \mathcal{Z} \subset \mathbb{R}^D$ be a GNN encoder and $h_\phi : \mathcal{Z} \to \mathbb{R}^C$ a classifier. $G$ is a matrix Lie group acting on $\mathcal{Z}$. We parameterize its Lie algebra $\mathfrak{g}$ with $K$ basis generators $\{A_k\}_{k=1}^K$, $A_k \in \mathbb{R}^{D \times D}$. To ensure bounded transformations, each generator is factored as $A_k = U_k V_k^\top$ with $U_k, V_k \in \mathbb{R}^{D \times r}$ and rank $r \ll D$. This constrains $\|A_k\|_F \leq \|U_k\|_F \|V_k\|_F$, providing architecture-level control over the proximity bound in Theorem~\ref{thm:proximity_bound}. A group action on $z$ is $z' = \exp\!\left(\sum_{k=1}^K t_k A_k\right) z,$ where $t \in \mathbb{R}^K$ is a coefficient vector predicted by a network $g_\psi$.

\subsection{GLIDE Algorithm}

We include the pseudocode for GLIDE in Appendix \ref{Appdx: Alg}. The encoder/classifier is trained in Stage 0, then frozen for Phases 1--2 where only the generator matrices and coefficient network are updated.

\textbf{Phase 1: Factual Orbit Learning}
\label{sec:factual orbit learning}
We learn $K$ factual generators ${A_{f,k}}{k=1}^K$ whose flows remain in the  label-stabilizer orbit of $z$ by minimizing $\mathcal{L}_\mathrm{ce}(\operatorname{softmax}(h_\phi(z_f)), y)$, where $z_f = \exp(\sum_k \alpha_k A_{f,k}) z$ with $\alpha_k \sim \mathcal{N}(0, I)$.
We enforce tangent alignment and Lie closure (Proposition \ref{prop:lie-stabilizer}), along with orthogonality and proximity (losses defined in Appendix \ref{Appdx: factual orbit learning}). The full factual objective is: $\mathcal{L}^{(f)}_{total} = \lambda_{ce}\mathcal{L}_{ce} + \lambda_{tan}\mathcal{L}_{tan} + \lambda_{closure}\mathcal{L}_{closure} + \lambda_{prox}\mathcal{L}_{prox} + \lambda_{ortho}\mathcal{L}_{ortho}$. 

\textbf{Phase 2: Counterfactual Reasoning via Lie Flow}
\label{sec: cf phase 2}
With $\{A_{f,k}\}$ fixed after Phase 1, we train $K$ counterfactual generators $\{A_{cf,k}\}$ together with a coefficient network $g_\psi(z, y_{cf}) \to t_{cf} \in \mathbb{R}^K$ that predicts the transformation magnitudes required to flip the prediction to the target class $y_{cf}$. Propositions \ref{prop:independence} and \ref{prop:adjoint} motivate $\mathcal{L}_{\mathrm{ortho}}$ and $\mathcal{L}_{\mathrm{adj}}$, respectively. All losses are detailed in Appendix \ref{Appdx: cf loss} to yield the final counterfactual objective,
$
  \mathcal{L}^{(cf)}_{\mathrm{total}} =
    \lambda_{\mathrm{margin}} \mathcal{L}_{\mathrm{margin}} +
    \lambda_{\mathrm{prox}} \mathcal{L}_{\mathrm{prox}} +
    \lambda_{\mathrm{entropy}} \mathcal{L}_{\mathrm{entropy}} +
    \lambda_{\mathrm{ortho}} \mathcal{L}_{\mathrm{ortho}} +
    \lambda_{\mathrm{adj}} \mathcal{L}_{\mathrm{adj}}.$
All loss terms are ablated in Appendix \ref{Appdx: loss ablation} and shown to be necessary.

\subsection{Spectral Theory of Two-Phase Training}
\label{sec:spectral_training}

Algorithm~\ref{alg:training}'s two-phase protocol fixes the stabilizer subgroup before exploring the transverse complement. Theorem~\ref{thm:phase_ordering} (Appendix~\ref{Appdx: phase ordering}) establishes this spectral rationale via Hessian curvature, which accelerates factual over counterfactual subspace convergence. The spectral gap $\Delta = \lambda_{\min}(H\vert{}_{\mathfrak{h}_z}) - \lambda_{\min}(H\vert{}_{\mathfrak{m}_z})$ governs phase separation and training interference. Large $\Delta$ yields shorter phases; small $\Delta$ makes overlap from joint training less harmful (Section~\ref{sec:spectral-validation}).

\subsection{Minimality and Sparsity of Counterfactual Generators}
\label{sec:sparsity}

A key requirement for interpretable explanations is conciseness.  Theorem~\ref{thm:sparsity} below (proof in Appendix \ref{Appdx: proof sparsity}) formalizes the sparsity constraint recovering the algebraically optimal counterfactual. Using Proposition~\ref{prop:independence}, the generator $k^*$ is guaranteed to be the semantically unique, minimum direction of change in model reasoning. See Section \ref{sec:validation_sparsity} for empirical validation.

\begin{theorem}[Optimal Generator Selection under One-Hot Restriction]
\label{thm:sparsity}
Under the assumptions of Proposition~\ref{prop:lie-stabilizer}, $\dim\mathfrak{m}_z = 1$.
Let $\{A_{cf,k}\}_{k=1}^K$ be Frobenius-orthogonal counterfactual generators with
projections $a_k := \langle A_{cf,k}, m\rangle_F$ onto the unit normal $m$ of
$\mathfrak{m}_z$. Among one-hot coefficient vectors $t = t_{k^*} e_{k^*}$
satisfying the first-order label-flip constraint $|t_{k^*} a_{k^*}| \geq \theta$,
the minimum-latent-displacement solution is attained at:
$
  k^* = \arg\max_k \frac{|a_k|}{\|A_{cf,k}z\|_2}, \text{with }
  |t_{k^*}^*| = \frac{\theta}{|a_{k^*}|}.
$
\end{theorem}

\section{Results}
\label{sec:results}

We evaluate factual and counterfactual baseline methods on synthetic and real-world benchmarks. \methodname{} achieves state-of-the-art performance on all metrics, datasets, and explanation modes.

\subsection{Factual Explanation Performance}
\label{sec:factual-baselines}

We compare \methodname\ to factual explainers GSAT~\citep{miao2022interpretablegeneralizablegraphlearning} and PGIB~\citep{seo2024interpretableprototypebasedgraphinformation}, and symmetry-discovery methods LieGAN~\citep{yang2023generativeadversarialsymmetrydiscovery} and Augerino$^+$~\citep{benton2020learninginvariancesneuralnetworks}. Both symmetry-discovery baselines are adapted for explainability (Appendix \ref{Appdx: factual baseline details}) to operate in the latent space of our frozen encoder $f_\theta$ and are evaluated with the same metrics as our method, ensuring that any difference in explanation quality reflects the method performance rather than representational capacity. 
Results for PGIB and GSAT are reported in Table~\ref{tab:factual_results}. Results on LieGAN and Augerino$^+$ are in Appendix \ref{Appdx: degeneracy}; they require extended discussion as they are symmetry-discovery methods, not inherently explainers. As shown in Table \ref{tab:factual_results}, \methodname{} outperforms all baselines. 

\begin{table}[ht]
\centering
\caption{Factual explanation and classification performance. Results are mean $\pm$ std over 10 runs. \methodname outperforms all baselines for classification and explanation.}
\label{tab:factual_results}
\resizebox{\textwidth}{!}{
\begin{tabular}{llccccc}
\toprule
\textbf{Method} & \textbf{Metric} & \textbf{BA\_2Motifs} & \textbf{MUTAG}
  & \textbf{PROTEINS} & \textbf{NCI1} & \textbf{AIDS} \\
\midrule
\multirow{4}{*}{\methodname}
 & Acc ($\uparrow$)    & $\mathbf{1.00 \pm 0.00}$ & $\mathbf{0.97 \pm 0.07}$ & $\mathbf{0.72 \pm 0.02}$ & $\mathbf{0.80 \pm 0.05}$ & $\mathbf{0.93 \pm 0.01}$ \\
 & Fid$+$ ($\downarrow$)& $\mathbf{0.00 \pm 0.00}$ & $\mathbf{0.02 \pm 0.01}$ & $\mathbf{0.04 \pm 0.01}$ & $\mathbf{0.00 \pm 0.00}$ & $\mathbf{0.05 \pm 0.00}$ \\
 & Fid$-$ ($\uparrow$) & $\mathbf{1.00 \pm 0.00}$ & $\mathbf{0.98 \pm 0.10}$ & $\mathbf{0.83 \pm 0.02}$ & $\mathbf{0.78 \pm 0.04}$ & $\mathbf{0.95 \pm 0.01}$ \\
\midrule
\multirow{4}{*}{GSAT}
 & Acc ($\uparrow$)    & $0.99 \pm 0.01$ & $0.91 \pm 0.03$ & $0.68 \pm 0.04$ & $0.69 \pm 0.02$ & $0.83 \pm 0.03$ \\
 & Fid$+$ ($\downarrow$)& $0.47 \pm 0.11$ & $0.34 \pm 0.02$ & $0.71 \pm 0.21$ & $0.54 \pm 0.6$ & $0.49 \pm 0.01$ \\
 & Fid$-$ ($\uparrow$) & $0.61 \pm 0.09$ & $0.42 \pm 0.32$ & $0.73 \pm 0.05$ & $0.62 \pm 0.05$ & $0.59 \pm 0.07$ \\
 \midrule
\multirow{4}{*}{PGIB}
 & Acc ($\uparrow$)    & $0.63 \pm 0.17$ & $0.90 \pm 0.01$ & $0.72 \pm 0.02$ & $0.66 \pm 0.02$ & $0.82 \pm 0.01$ \\
 & Fid$+$ ($\downarrow$)& $0.49 \pm 0.15$ & $0.59 \pm 0.20$ & $0.60 \pm 0.13$ & $0.52 \pm 0.16$ & $0.28 \pm 0.04$ \\
 & Fid$-$ ($\uparrow$) & $0.83 \pm 0.16$ & $0.75 \pm 0.08$ & $0.64 \pm 0.02$ & $0.45 \pm 0.12$ & $0.51 \pm 0.02$ \\
\bottomrule
\end{tabular}
}
\end{table}

\subsubsection{Explanatory Subgraph Visualizations}
\label{Appdx: visualizations}

\begin{figure}
    \centering
    \includegraphics[width=0.95\linewidth]{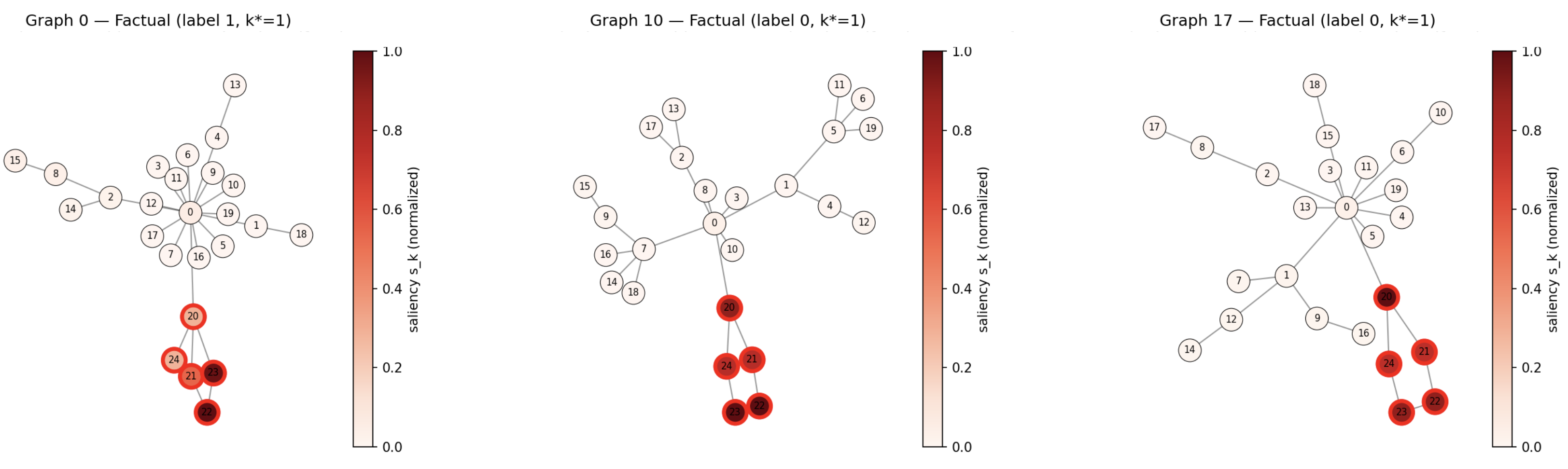}
    \caption{Visualizations of factual explanations on BA-2Motifs via GLIDE. GLIDE fully recovers the exact ground truth motifs on both house-motif graphs and cycle-motif graphs.}
    \label{fig: visualizations}
\end{figure}

Figure \ref{fig: visualizations} visualizes the top-k nodes under the dominant factual generator, illustrating that the saliency-selected explanatory nodes are correct. For BA-2Motifs, the top-5 explantory nodes overlap with the ground-truth motif exactly on 100\% (for cycle) and 92\% (for house) of test samples. All explanations that do not have full motif recovery identify $\geq 3$ motif nodes. 

\paragraph{Collapse of symmetry-discovery baselines.}
Table~\ref{tab:degeneracy} in Appendix~\ref{Appdx: degeneracy} reveals that both LieGAN and Augerino$^+$ learn near-degenerate generators. We find that $\|A_{f,k^*}\|_F < 0.05$ for both methods, producing orbit radii $\|g(\boldsymbol{t})z - z\|_2 < 0.001$ and group elements satisfying $\|\exp(\sum_k t_k A_{f,k^*}) - I\|_F < 0.001$. The reported $\mathrm{Fid}^- \approx 1.0$ therefore reflects the trivial fact that the identity transformation preserves the class label, not that a meaningful factual explanation has been found. This collapse arises because neither method optimizes an objective requiring a non-trivial orbit. LieGAN's adversarial loss and Augerino$^+$'s invariance loss are both minimized by $A_{f,k^*} \to 0$. \methodname\ avoids this by construction as the margin loss $\max(0, \gamma - \Delta_f(z', y))$ is zero only when $z'$ is confidently inside the class region, which requires the orbit to move $z$ by a non-trivial amount.

\subsection{Counterfactual Explanation Performance}
\label{sec:cf-baselines}

We compare against CLEAR~\citep{ma2022cleargenerativecounterfactualexplanations} (VAE latent traversal), D4~\citep{chen2023d4explainerindistributiongnnexplanations} (diffusion), and GCFExplainer~\citep{kosan2022globalcounterfactualexplainergraph} and COMRECGC~\citep{fournier2025comrecgcglobalgraphcounterfactual} (random walks for global counterfactuals). We report CF Validity (rate at which $z'$ attains the target label) and CF Proximity (latent displacement $\|z_{cf} - z\|_2$, measuring latent drift, computed only over valid counterfactuals to measure the latent space proximity for all baselines; no graph-space edit distance is used). All entries are directly comparable on a shared scale.
Implementation details are in Appendix~\ref{Appdx: cf baseline details}. \methodname{} outperforms all baseline methods for CF Validity and CF Proximity (Table \ref{tab:counterfactual_results}), and the latent displacement $\mathcal{L}_{\mathrm{prox}}$ remains tightly bounded. Baselines have much worse CF Proximity, serving as a proxy which suggests the presence of the OOD drift problem identified in Section~\ref{sec:stabilizer}. 

\begin{table}[ht!]
\centering
\caption{Counterfactual explanation performance. Results are mean $\pm$ std over 10 runs. \methodname{} surpasses all baselines in both CF Validity and Proximity metrics.}
\label{tab:counterfactual_results}
\resizebox{\textwidth}{!}{
\begin{tabular}{llccccc}
\toprule
\textbf{Method} & \textbf{Metric} & \textbf{BA\_2Motifs} & \textbf{MUTAG}
  & \textbf{PROTEINS} & \textbf{NCI1} & \textbf{AIDS} \\
\midrule
\multirow{2}{*}{\methodname}
 & CF Validity ($\uparrow$)   & $\mathbf{1.00 \pm 0.00}$ & $\mathbf{0.99 \pm 0.00}$ & $\mathbf{0.91 \pm 0.14}$ & $\mathbf{0.88 \pm 0.01}$ & $\mathbf{0.97 \pm 0.05}$ \\
 & CF Prox ($\downarrow$)     & $\mathbf{2.74 \pm 1.94}$ & $\mathbf{2.07 \pm 0.21}$ & $\mathbf{1.30 \pm 1.84}$ & $\mathbf{1.38 \pm 0.12}$ & $\mathbf{3.11 \pm 0.31}$ \\
\midrule
\multirow{2}{*}{CLEAR}
 & CF Validity ($\uparrow$) & $0.80 \pm 0.01$ & $0.99 \pm 0.00$ & $0.62 \pm 0.00$ & $0.82 \pm 0.16$ & $0.91 \pm 0.01$ \\
 & CF Prox ($\downarrow$)   & $7.95 \pm 1.03$ & $8.97 \pm 1.03$ & $14.61 \pm 7.24$ & $393.40 \pm 343.98$ & $7.93 \pm 1.16$ \\
\midrule
\multirow{2}{*}{GCFExplainer}
 & CF Validity ($\uparrow$) & $0.92 \pm 0.01$ & $0.93 \pm 0.00$ & $0.89 \pm 0.01$ & $0.88 \pm 0.05$ & $0.94 \pm 0.01$ \\
 & CF Prox ($\downarrow$)   & $12.68 \pm 6.33$ & $37.60 \pm 1.71$ & $47.84 \pm 3.20$ & $38.69 \pm 0.82$ & $16.97 \pm 2.06$ \\
\midrule
\multirow{2}{*}{COMRECGC}
 & CF Validity ($\uparrow$) & $0.52 \pm 0.00$ & $0.93 \pm 0.00$ & OOM & $0.87 \pm 0.02$ & $0.92 \pm 0.00$ \\
 & CF Prox ($\downarrow$)   & $4.65 \pm 0.00$ & $10.83 \pm 0.06$ & OOM & $11.67 \pm 0.15$ & $3.86 \pm 0.02$ \\
\midrule
\multirow{2}{*}{D4 Explainer}
 & CF Validity ($\uparrow$) & $0.49 \pm 0.01$ & OOM & OOM & OOM & OOM \\
 & CF Prox ($\downarrow$)   & $7.83 \pm 2.54$ & OOM & OOM & OOM & OOM \\
\bottomrule
\end{tabular}
}
\end{table}

We provide two additional ablations in Appendix \ref{Appdx: CF ablations} showing that GLIDE outperforms CF generation via (1) raw gradient-ascent in latent space, and (2) an ungrounded low-rank perturbation without the exponential map or reductive-decomposition losses (Tables \ref{tab:cf_abaltions_validity} and \ref{tab:cf_abaltions_proximity}). This isolates the group-exponential parameterization and the reductive-decomposition/ closure losses, while holding the low-rank architecture fixed. Both perform substantially worse than GLIDE, providing direct empirical support for the necessity of the Lie-theoretic structure.

\subsection{Visualization of Factual Orbits and Counterfactual Trajectories}
\label{sec:visualization}

\begin{figure}[t]
  \centering
  \includegraphics[width=\linewidth]{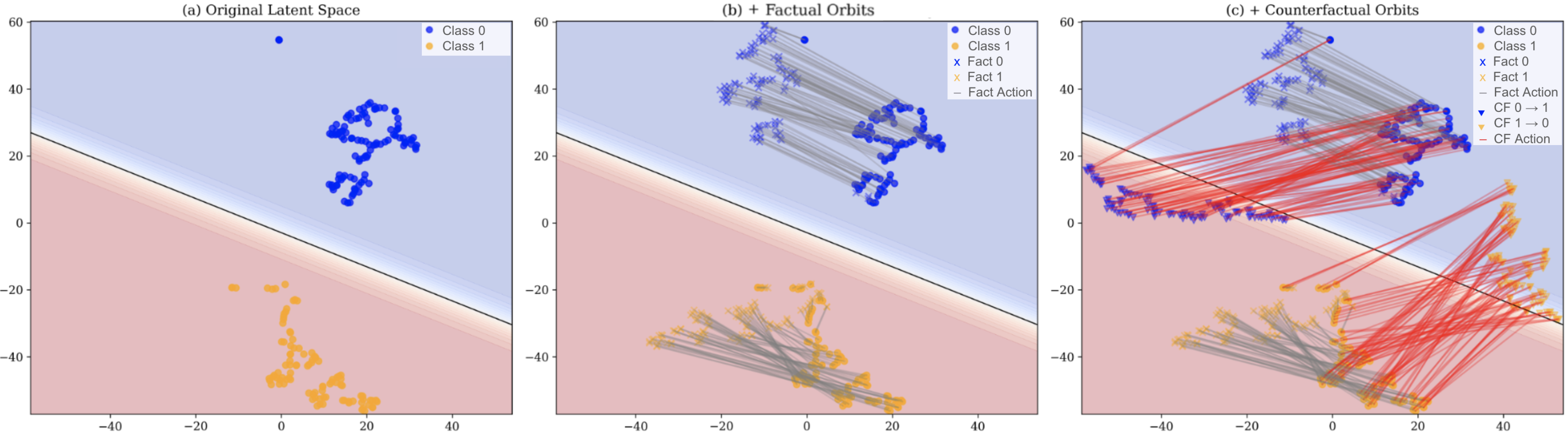}
  \caption{
    \textbf{Lie-theoretic decomposition of latent transformations via \methodname{}.}
    (a) Learned latent space with decision boundary; circles denote classes 0 (blue) and 1 (orange).
    (b) $\times$ marks factual explanations along flows (gray) from $\mathfrak{h}_z$.
    (c) Triangles mark counterfactuals (red directions) that lie in the complementary subspace $\mathfrak{m}_z$.
    This illustrates the reductive decomposition $\mathfrak{g} = \mathfrak{h}_z \oplus \mathfrak{m}_z$.
    }
  \label{fig:latent_viz}
\end{figure}

Figure~\ref{fig:latent_viz} illustrates the geometric structure of the learned latent space. Factual flows remain within each class region, while counterfactual flows cross the decision boundary, confirming the structure of Definitions~\ref{def:factual_explanation} and~\ref{def:counterfactual_explanation}. In the PCA visualization, Class 0 (blue) and Class 1 (orange) form distinct clusters, with counterfactual trajectories (red) crossing into the target class. The trajectories remain near the boundary, reflecting the latent displacement guarantee of Theorem~\ref{thm:proximity_bound} and the reductive decomposition of Proposition~\ref{thm:reductive}, which together yield the clean partition of latent transformations.

\section{Empirical Validation of Theoretical Guarantees}
\label{sec:empirical_validation}

In this section, we validate each theoretical guarantee in Section~\ref{sec:theory} with experimental evidence on BA-2Motifs. The theory itself makes no dataset-specific claims. It follows that the validation holds across datasets, each showing this behavior. For complete analysis across datasets, and full details on all validation protocol implementations, please see Appendix~\ref{Appdx: empirical validation details}.

\textbf{Validation of Theorem ~\ref{thm:foliation}: The Decision Boundary as a Counterfactual Leaf Space.}
\label{sec:validation_theorem_foliation}
For each test embedding $z$ we binary-search for the minimal $\alpha^* \in [0,1]$ such that $\hat{y}(\exp(\alpha^* B)\cdot z) = y_\mathrm{cf}$, where $B = \sum_k t_{cf,k}A_{cf,k}$. The boundary is recovered for all 200 test samples, all lying on $\partial\mathcal{Z}_y$, with $\bar{\alpha}^* = 0.198 \pm 0.049$. The recovered points form the decision boundary (Figure~\ref{fig:decision_boundary}, left), confirming the foliation of Theorem~\ref{thm:foliation} (see Appendix~\ref{Appdx:boundary_details} for the full protocol).

\textbf{Validation of Theorem~\ref{thm:proximity_bound}: Latent Displacement Guarantees.}
\label{sec:validation_proximity}
The effective $B$-norm is $3.317$ (mean $z$-norm $3.282$). Since $\bar{\alpha}^* = 0.198$, the mean boundary displacement is $\approx 19.8\%$ of the full transformation (well within the bound of Theorem~\ref{thm:proximity_bound}). No sample requires more than $51.4\%$ (Figure \ref{fig:decision_boundary}), confirming that counterfactual flows remain nearby in latent space. We provide full analysis in Appendix \ref{Appdx:proximity_bound}, and Figure \ref{fig: ood} shows decreasing proximity over epochs.

\textbf{Validation of Theorem~\ref{thm:sparsity}: Winner-Take-All Recovers the Minimum-Norm Generator.}
\label{sec:validation_sparsity}
The coefficient network concentrates all magnitude on a single generator $A_0$ with $\|A_0\|_F = 0.2447$ (mean coefficient $13.56$; all other generators $\approx 0$), and CF Fidelity $= 1.000$ is achieved using only this top-1 generator, verifying that a single Lie algebra direction suffices to characterize the full decision boundary crossing (Theorem~\ref{thm:sparsity}). Appendix \ref{Appdx:sparsity_validation} has the full protocol and discussion.

\textbf{Validation of Theorem \ref{thm:phase_ordering}: Spectral Theory of Two-Phase Training}
\label{sec:spectral-validation}
We validate that two-phase training is spectrally necessary via the experiemnt detailed in Appendix \ref{Appdx:phase_ordering}. $\mathrm{Fid}^-$ is maximized at the start of Phase 1 ($\tau_f \approx 0$), while CF Fidelity reaches $1.000$ within $\tau_{cf} = 5$ epochs of Phase 2, confirming $\tau_f < \tau_{cf}$ (Figure~\ref{fig:theorem5}). In the joint-training ablation (Figure~\ref{fig:joint_training}), the same staircase ordering emerges without explicit phase separation, driven purely by the measured spectral gap ($\lambda_f = 1086 > \lambda_{cf} = 475$), directly validating the curvature inequality of Theorem~\ref{thm:phase_ordering}. 

\section{Discussion, Limitations, and Future Directions}
\label{sec:discussion}

\textbf{Discussion.} 
\methodname{} is a factual and counterfactual explainer grounded in Lie theory. A canonical reductive decomposition of a learned Lie algebra admits a single algebraic view where factual reasoning is motion within the label-stabilizer orbit, and counterfactual reasoning is flow across the decision boundary. 
Proposition~\ref{thm:reductive} and Theorems \ref{thm:foliation}--\ref{thm:phase_ordering} establish a formal geometric framework for GNN explanation with provable guarantees.
\methodname{} outperforms all baselines across all benchmarks and metrics. Section~\ref{sec:empirical_validation} confirms the theory: decision boundary foliation, proximity control, spectral convergence ordering, and winner-take-all sparsity all emerge in the learned latent space.

\textbf{Limitations.}
Three limitations merit acknowledgment. First, the approximation in Theorem~\ref{thm:sparsity} is first-order in $\|t\|_1$. For a linear head, the label-flip condition itself is exact, so the remaining approximation is in the exponential map; for large transformations, higher-order corrections from the Baker-Campbell-Hausdorff (BCH) formula may shift the argmin. Second, while the low-rank factorization $A_k = U_k V_k^\top$ controls the latent displacement bound, the effect of rank $r$ on expressiveness vs. manifold fidelity could be explored. Third, GLIDE provides factual explanations in the graph space, but, adding a decoder for discrete counterfactual edits in the graph space is open work.

\textbf{Future directions.}
Natural extensions include: (i) replacing the $\ell_2$ proximity loss with a Riemannian geodesic distance on $G$, improving the tightness of Theorem~\ref{thm:proximity_bound}; (ii) generalizing from binary to multi-class counterfactuals by defining one complement subalgebra per target class (discussed in Appendix \ref{Appdx: multi-class}); (iii) applying \methodname{} to node-level explanation, where the group action must respect local neighborhood structure; (iv) investigating connections to topological data analysis, where the stabilizer orbits may be related to persistent homology classes of the decision boundary; (v) extending \methodname{} to non-graph domains.

\subsection*{AI use statement}

We used generative AI tools minimally to help with basic tasks which do not involve intellectual contributions. We wrote all original text ourselves and occasionally used AI to edit prose for concision and clarity. We also used AI to help with the implementation of some supporting analysis and figure code. We did not use AI for any implementation of our main method. All experiments were designed and run by the authors, and their outputs were inspected by the authors, All numerical claims were checked against the saved outputs. The authors take full responsibility for the content, claims, code, figures, and artifacts of this work.

\subsection*{Ethics statement}

We believe that the ethical and societal implications of this work are consistent with those commonly encountered in machine learning research for scientific discovery, and we do not identify any specific risks that warrant additional discussion beyond standard considerations (i.e., responsible use).

\subsection*{Reproducibility statement}

All datasets used are available for download from the original source. All code needed to reproduce experiments and generate all figures within the paper is available in the supplementary material, and experimental setup information is outlined in the README. Follow the guidelines on the supplementary material README pages to reproduce the performance results, as well as the plots presented throughout the paper.

\bibliographystyle{unsrtnat}
\bibliography{references}

\appendix

\section{Table of Contents}
\label{Appx: toc}

\begin{itemize}
  \item[\ref{Appx: symbols}] List of Symbols \dotfill \pageref{Appx: symbols}
  \item[\ref{Appdx: notation}] Notation \dotfill \pageref{Appdx: notation}
  \item[\ref{Appdx: Lie background}] Lie Groups and Lie Actions \dotfill \pageref{Appdx: Lie background}
  \item[\ref{Appdx: Alg}] Algorithm \dotfill \pageref{Appdx: Alg}
  \item[\ref{Appx: proofs}] Proofs of all Theorems and Propositions \dotfill \pageref{Appx: proofs}
  \begin{itemize}
    \item[\ref{Appdx: thm reductive}] Proof of Proposition~\ref{thm:reductive}: Reductive Decomposition and Factored Group Action \dotfill \pageref{Appdx: thm reductive}
    \item[\ref{Appdx: proof prop label-stabilizer}] Proof of Proposition~\ref{prop:lie-stabilizer}: Lie Algebra of the Label-Stabilizer \dotfill \pageref{Appdx: proof prop label-stabilizer}
    \item[\ref{Appdx: hyperplane lemma}] Lemma \ref{lem:rank-one} Codimension-one Structure of the Label Differential \dotfill \pageref{lem:rank-one}
   \item[\ref{Appdx: thm foliation}] Proof of Theorem~\ref{thm:foliation}: Factual Orbits Foliate the Class Manifold \dotfill \pageref{Appdx: thm foliation}

   
    \item[\ref{Appdx: proof of proximity bound}] Proof of Theorem~\ref{thm:proximity_bound}: Latent Displacement Bound \dotfill \pageref{Appdx: proof of proximity bound}
    \item[\ref{Appdx: proof sparsity}] Proof of Theorem~\ref{thm:sparsity}: Winner-Take-All Recovers the Minimum-Norm Generator \dotfill \pageref{Appdx: proof sparsity}
    \item[\ref{Appdx: thm proximity bound monotonically tightens}] Theorem~\ref{thm:dynamic_proximity}: Proximity Bound Tightens Monotonically Over Training \dotfill \pageref{Appdx: thm proximity bound monotonically tightens}
    \item[\ref{Appdx: phase ordering}] Theorem~\ref{thm:phase_ordering} with Proof: Two-Phase Ordering is Spectrally Necessary \dotfill \pageref{Appdx: phase ordering}
  \end{itemize}
  \item[\ref{Appdx: factual orbit learning}] Factual Orbit Learning: Orthogonality and Proximity Loss \dotfill \pageref{Appdx: factual orbit learning}
  \item[\ref{Appdx: cf loss}] Counterfactual Learning Losses \dotfill \pageref{Appdx: cf loss}
  \begin{itemize}
    \item[\ref{sec:independence}] Orthogonality Loss and Independence of Counterfactual Directions \dotfill \pageref{sec:independence}
    \item[\ref{sec:adjoint}] Adjoint Loss and Adjoint Consistency of the Decomposition \dotfill \pageref{sec:adjoint}
    \item[\ref{appdx: sparsity loss}] Sparsity Loss \dotfill \pageref{appdx: sparsity loss}
    \begin{itemize}
      \item[\ref{Apdx: sufficeincy and sparsity}] Top-1 Generator Sparsity \dotfill \pageref{Apdx: sufficeincy and sparsity}
    \end{itemize}
    \item[\ref{appdx: margin loss}] Margin Loss \dotfill \pageref{appdx: margin loss}
    \item[\ref{appdx: prox loss}] Proximity Loss \dotfill \pageref{appdx: prox loss}
  \end{itemize}
  \item[\ref{Appdx: loss ablation}] Factual and Counterfactual Loss Ablations \dotfill \pageref{Appdx: loss ablation}
  \item[\ref{Appdx: Lie related work}] Symmetry Discovery via Lie Algebra Parameterization \dotfill \pageref{Appdx: Lie related work}
    \begin{itemize}
      \item[\ref{Appdx: factual baseline details}] LieGAN and Augerino$^+$ as Factual Explainers \dotfill \pageref{Appdx: factual baseline details}
    
      \begin{itemize}
        \item[\ref{subsec: liegan}] LieGAN \dotfill \pageref{subsec: liegan}
        \item[\ref{subsec: augerino}] Augerino$^+$ \dotfill \pageref{subsec: augerino}
        \item[\ref{subsec: unified eval}] Unified Evaluation \dotfill \pageref{subsec: unified eval}
        \item[\ref{subsec: distinction from glide}] Key Distinction from \methodname \dotfill \pageref{subsec: distinction from glide}
      \end{itemize}
    
      \item[\ref{Appdx: degeneracy}] Degeneracy of LieGAN and Augerino$^+$ Baselines \dotfill \pageref{Appdx: degeneracy}
    \end{itemize}

    \item[\ref{Appdx: cf baseline details}] Counterfactual Baseline Details \dotfill \pageref{Appdx: cf baseline details}

    \begin{itemize}
      \item[\ref{subsec: shared metrics}] Shared Metrics \dotfill \pageref{subsec: shared metrics}
      \item[\ref{subsec: shared adaptation}] Shared Adaptation \dotfill \pageref{subsec: shared adaptation}
    
      \begin{itemize}
        \item[\ref{subsec: clear}] CLEAR \dotfill \pageref{subsec: clear}
        \item[\ref{subsec: gcfexplainer}] GCFExplainer \dotfill \pageref{subsec: gcfexplainer}
        \item[\ref{subsec: d4}] D4Explainer \dotfill \pageref{subsec: d4}
      \end{itemize}
    
      \item[\ref{subsec: cf distinct from glide}] Key Distinction from \methodname \dotfill \pageref{subsec: cf distinct from glide}
      \item[\ref{Appdx: CF ablations}] Additional Ablations \dotfill \pageref{Appdx: CF ablations}
    \end{itemize}
    
    \item[\ref{Appdx: empirical validation details}] Empirical Validation Details \dotfill \pageref{Appdx: empirical validation details}
    \begin{itemize}
      \item[\ref{Appdx: prop 1 validation}] Validation of Proposition 1 Assumptions \dotfill \pageref{Appdx: prop 1 validation}
      \item[\ref{Appdx:boundary_details}] Validation of Theorem~\ref{thm:foliation}: Full Boundary Analysis \dotfill \pageref{Appdx:boundary_details}
      \item[\ref{Appdx:proximity_bound}] Validation of Theorem~\ref{thm:proximity_bound}: Latent Displacement Guarantees \dotfill \pageref{Appdx:proximity_bound}
      \item[\ref{Appdx:phase_ordering}] Theorem~\ref{thm:phase_ordering}: Spectral Validation Details \dotfill \pageref{Appdx:phase_ordering}
      \item[\ref{Appdx:sparsity_validation}] Theorem~\ref{thm:sparsity}: Generator Diagnostic Details \dotfill \pageref{Appdx:sparsity_validation}
    \end{itemize}
    
    \item[\ref{Appdx: linear gradient flow}] Linearized Gradient Flow \dotfill \pageref{Appdx: linear gradient flow}

    \item[\ref{Appdx: multi-class}] Extending GLIDE to Multi-Class Setting \dotfill \pageref{Appdx: multi-class}

    \item[\ref{Appdx: continuity and diffy}] Guarantees and Bounds on Continuity and Differentiability \dotfill \pageref{Appdx: continuity and diffy}

    \item[\ref{Appdx: exp setup}] Computer Resources \dotfill \pageref{Appdx: exp setup}

\end{itemize}

\section{List of Symbols}
\label{Appx: symbols}

\begin{center}
\renewcommand{\arraystretch}{1.3}
\begin{longtable}{@{}p{0.30\textwidth}p{0.66\textwidth}@{}}
\toprule
\textbf{Symbol} & \textbf{Description} \\
\midrule
\endfirsthead

\toprule
\textbf{Symbol} & \textbf{Description} \\
\midrule
\endhead

\midrule
\multicolumn{2}{r}{\textit{Continued on next page}} \\
\endfoot

\bottomrule
\endlastfoot

\multicolumn{2}{l}{\textit{Graphs and Input Space}} \\
\midrule
$\mathcal{G} = (\mathcal{V}, \mathcal{E}, X)$ & Attributed input graph \\
$\mathcal{V}$              & Set of $N$ nodes \\
$\mathcal{E}$              & Set of edges \\
$X \in \mathbb{R}^{N \times d_0}$ & Node feature matrix \\
$N$                        & Number of nodes \\
$d_0$                      & Node feature dimension \\
$A_G$                      & Adjacency matrix of graph $\mathcal{G}$ \\
$\mathcal{G}_{\mathrm{Sub}}$ & Explanatory subgraph \\
\midrule
\multicolumn{2}{l}{\textit{Networks, Encoders, and Latent Space}} \\
\midrule
$f_\theta : \mathcal{G} \to \mathcal{Z}$     & GNN encoder with parameters $\theta$ \\
$h_\phi : \mathcal{Z} \to \mathbb{R}^C$ & \text{Logit classifier with parameters } $\phi$ \\
$g_\psi : \mathcal{Z} \times \mathcal{Y} \to \mathbb{R}^K$ & Coefficient network with parameters $\psi$ \\
$\mathcal{Z} \subset \mathbb{R}^D$           & Latent embedding space \\
$D$                                           & Latent space dimension \\
$C$                                           & Number of classes \\
$\Delta^{C-1}$                               & Probability simplex over $C$ classes \\
$z = f_\theta(\mathcal{G})$                  & Graph embedding \\
$z_f$                                         & Factually transformed embedding \\
$z_{cf},\, z'$                               & Counterfactually transformed embedding \\
$z^*$                                         & Minimal-displacement counterfactual embedding \\
$y(z)$                      & Classification margin $[h_\phi(z)]_c-\max_{c'\neq c}[h_\phi(z)]_{c'}$, $c=\hat y(z)$ \\
$\hat{y}(z) = \operatorname{argmax}_c [h_\phi(z)]_c$     & Predicted class label \\
$y$                                           & Ground-truth class label \\
$y_{\mathrm{cf}}$                            & Target counterfactual class label \\
\midrule
\multicolumn{2}{l}{\textit{Lie Groups, Lie Algebras, and Geometry}} \\
\midrule
$G$                         & Lie group acting smoothly on $\mathcal{Z}$ \\
$e \in G$                   & Identity element of $G$ \\
$\mathfrak{g} = T_e G$      & Lie algebra of $G$ (tangent space at $e$) \\
$[\cdot, \cdot]$            & Lie bracket; for matrix groups, $[A,B] = AB - BA$ \\
$\exp : \mathfrak{g} \to G$ & Exponential map \\
$\mathrm{Ad}_g(X) = gXg^{-1}$ & Adjoint representation of $G$ on $\mathfrak{g}$ \\
$\mathrm{ad}_X(Y) = [X, Y]$ & Infinitesimal adjoint (adjoint action of $\mathfrak{g}$) \\
$H_z$                       & Label-preserving set $\{g:\hat y(g\cdot z)=\hat y(z)\}$ (open in $G$; not a subgroup) \\
$H_z^0$                     & Connected Lie subgroup with Lie algebra $\mathfrak h_z$ \\
$\mathfrak{h}_z = \ker\ell_z$ & Factual subspace \\
$\mathfrak{m}_z = \mathfrak{h}_z^\perp$ & Frobenius-orthogonal complement of $\mathfrak{h}_z$; counterfactual subspace \\
$G / H_z^0$                 & Reductive homogeneous space of counterfactual directions \\
$\mathcal{Z}_y$             & Class manifold $\{z \in \mathcal{Z} : \hat{y}(z) = y\}$ \\
$\partial \mathcal{Z}_y$    & Decision boundary of class $y$ \\
$\mathcal{O}_{\hat{y}}(z)$  & Factual stabilizer orbit of $z$ under class $\hat{y}$ \\
$\mathcal{T}_{y_\mathrm{cf}}(z)$ & Counterfactual transverse orbit of $z$ \\
$\langle A, B \rangle_F = \mathrm{Tr}(A^\top B)$ & Frobenius inner product \\
$\|\cdot\|_F$               & Frobenius norm \\
$\ell_z(A) = \nabla_z y(z)^\top Az$ & Label differential; $\mathfrak h_z=\ker\ell_z$ \\
\midrule
\multicolumn{2}{l}{\textit{Generators and Coefficients}} \\
\midrule
$K$                              & Number of Lie algebra basis generators \\
$\{A_k\}_{k=1}^K$               & Learned Lie algebra basis generators, $A_k \in \mathbb{R}^{D \times D}$ \\
$\{A_{f,k}\}_{k=1}^K$           & Factual generators (label-preserving, Phase 1) \\
$\{A_{cf,k}\}_{k=1}^K$          & Counterfactual generators (label-altering, Phase 2) \\
$A_{f,k^*}$                     & Dominant factual generator \\
$A_{cf,k^*}$                    & Dominant counterfactual generator \\
$k^* = \arg\max_k s_k$          & Index of dominant generator \\
$U_k, V_k \in \mathbb{R}^{D \times r}$ & Low-rank factors of generator $A_k = U_k V_k^\top$ \\
$r$                              & Rank of low-rank generator factorization ($r \ll D$) \\
$t \in \mathbb{R}^K$            & Coefficient vector for group transformation \\
$t_{cf} \in \mathbb{R}^K$       & Counterfactual coefficient vector predicted by $g_\psi$ \\
$\alpha_k$                       & Randomly sampled factual coefficients (Phase 1 training) \\
$B = \sum_k t_{cf,k} A_{cf,k}$  & Combined counterfactual transformation matrix \\
$s_k = \|\nabla_X\, t_{f,k}\|_2$ & Saliency score for generator $k$ over input $X$ \\
$M = \max_k \|A_k\|_F$          & Upper bound on generator Frobenius norms \\
$\alpha^*$                       & Minimal fraction of $B$ required to reach $\partial\mathcal{Z}_y$ \\
\midrule
\multicolumn{2}{l}{\textit{Loss Functions and Training}} \\
\midrule
$\mathcal{L}_{\mathrm{ce}}$        & Cross-entropy classification loss \\
$\mathcal{L}_{\mathrm{total}}$     & Total counterfactual training objective (Phase 2) \\
$\mathcal{L}_{\mathrm{margin}}$    & Margin-based label-flip loss \\
$\mathcal{L}_{\mathrm{prox}}$      & Latent displacement loss ($\|z_{cf} - z\|_2^2$) \\
$\mathcal{L}_{\mathrm{entropy}}$   & Entropy-based sparsity loss (winner-take-all) \\
$\mathcal{L}_{\mathrm{ortho}}$     & Counterfactual generator orthogonality loss \\
$\mathcal{L}_{\mathrm{adj}}$       & Adjoint regularization loss (enforces reductive structure) \\
$\mathcal{L}_{\mathrm{ortho}}^f$   & Factual generator orthogonality loss (Phase 1) \\
$\mathcal{L}_{\mathrm{prox}}^f$    & Factual proximity loss (Phase 1) \\
$\lambda_1, \ldots, \lambda_5$     & Loss weighting hyperparameters (Phase 2 objective) \\
$\gamma$                           & Decision margin hyperparameter \\
$\tau$                             & Temperature parameter for Softmax sparsity \\
$\eta$                             & Gradient flow learning rate \\
\midrule
\multicolumn{2}{l}{\textit{Spectral and Hessian Quantities}} \\
\midrule
$H = \nabla^2 \mathcal{L}(\theta^*)$   & Hessian of total training loss at critical point $\theta^*$ \\
$H|_{\mathfrak{h}_z}$                  & Hessian restricted to factual subspace \\
$H|_{\mathfrak{m}_z}$                  & Hessian restricted to counterfactual subspace \\
$\lambda_{\min}(H|_{\mathfrak{h}_z})$  & Minimum eigenvalue of factual Hessian \\
$\lambda_{\min}(H|_{\mathfrak{m}_z})$  & Minimum eigenvalue of counterfactual Hessian \\
$\lambda_* = \lambda_{\min}(H|_{\mathfrak{m}_z})$ & Minimum curvature of counterfactual subspace \\
$\Delta = \lambda_{\min}(H|_{\mathfrak{h}_z}) - \lambda_{\min}(H|_{\mathfrak{m}_z})$ & Spectral gap between factual and counterfactual subspaces \\
$\tau_f = 1/\lambda_{\min}(H|_{\mathfrak{h}_z})$   & Characteristic convergence timescale of factual generators \\
$\tau_{cf} = 1/\lambda_{\min}(H|_{\mathfrak{m}_z})$ & Characteristic convergence timescale of counterfactual generators \\
$M(n) = \max_k \|A_{cf,k}^{(n)}\|_F$ & Maximum counterfactual generator norm at gradient step $n$ \\
\midrule
\multicolumn{2}{l}{\textit{Evaluation Metrics}} \\
\midrule
$\mathrm{Fid}^+$ & Necessity fidelity: prediction drop when dominant generator is removed \\
$\mathrm{Fid}^-$ & Sufficiency fidelity: target-class probability using only dominant generator \\
$\mathrm{CF\text{-}Fid}$ & Counterfactual fidelity: fraction of valid counterfactuals produced \\
$\mathrm{CF\text{-}Prox}$ & Counterfactual proximity: mean latent displacement $\|z_{cf} - z\|_2$ \\
$\delta$               & Proximity tolerance ($\|z' - z\|_2 \leq \delta$) \\

\end{longtable}
\end{center}

\section{Notation}
\label{Appdx: notation}

Let an attributed graph be $\mathcal{G} = (\mathcal{V}, \mathcal{E}, X)$, where $\mathcal{V}$ is a set of $N$ nodes, $\mathcal{E}$ is a set of edges, and $X \in \mathbb{R}^{N \times d_0}$ is the node feature matrix. A GNN encoder $f_\theta: \mathcal{G} \to \mathcal{Z} \subset \mathbb{R}^D$ produces a global graph embedding $z = f_\theta(\mathcal{G})$ via $L$ rounds of neighborhood aggregation followed by a readout function. A logit classifier $h_\phi : \mathcal{Z} \to \mathbb{R}^C$ produces a vector of  class logits; the predicted label is $\hat{y}(z) = \operatorname{argmax}_c[h_\phi(z)]_c$, with probabilities $\operatorname{softmax}(h_\phi(z)) \in \Delta^{C-1}$. In all experiments $h_\phi$ is a single linear layer, so $\nabla_z y$ is constant and the decision boundary in $\mathcal Z\subset\mathbb R^D$ is an affine hyperplane.

\section{Lie Groups and Lie Actions}
\label{Appdx: Lie background}

A Lie group $G$ is a smooth manifold that simultaneously carries a group structure compatible with its topology. The Lie algebra $\mathfrak{g} = T_e G$ is the tangent space at the identity element $e \in G$; it is a vector space closed under the Lie bracket $[\cdot,\cdot]$. For matrix groups, $[A, B] = AB - BA$.

The exponential map $\exp: \mathfrak{g} \to G$, defined by
\begin{equation}
  \exp(A) = \sum_{n=0}^{\infty} \frac{A^n}{n!},
\end{equation}
is a local diffeomorphism near $0 \in \mathfrak{g}$. It provides a parametric family of smooth, invertible group elements: for any $A \in \mathfrak{g}$ and $t \in \mathbb{R}$, the curve $\gamma(t) = \exp(tA) \cdot z$ is a smooth one-parameter subgroup trajectory in $G$ passing through $z$ at $t=0$.

The adjoint representation $\text{Ad}: G \to \mathrm{GL}(\mathfrak{g})$ is defined by $\text{Ad}_g(X) = g X g^{-1}$, with infinitesimal generator $\text{Ad}_X(Y) = [X, Y]$. It characterizes how the group acts on its own Lie algebra and is central to our disentanglement construction.

\section{Algorithm}
\label{Appdx: Alg}

Our symmetry-explainable two-phase training protocol follows the algorithmic steps outlined in Section \ref{sec:methods}, and is detailed below. $\mathcal{L}_{\mathrm{total}}$ is given in full in Section \ref{sec: cf phase 2}.

\begin{algorithm}[tb]
  \caption{Symmetry-Explainable Training Protocol}
  \label{alg:training}
\begin{algorithmic}
  \STATE {\bfseries Input:} Graph dataset $\mathcal{D}$, encoder $f_\theta$,
    factual generators $\{A_{f,k}\}$, CF generators $\{A_{cf,k}\}$,
    coefficient network $g_\psi$

  \STATE \textbf{Phase 1: Factual Orbit Learning}
  \WHILE{not converged}
    \STATE Sample $(G, y) \sim \mathcal{D}$; compute $z \leftarrow f_\theta(G)$
    \STATE Sample $\alpha \sim \mathcal{N}(0, I_K)$
    \STATE $z_f \leftarrow \exp\!\left(\sum_k \alpha_k A_{f,k}\right) z$

    \STATE Compute decision gradient $\nabla_z y(z)$

    \STATE Update $\{A_{f,k}\}$ to minimize
    \[
    \mathcal{L}_\mathrm{ce}(\operatorname{softmax}(h_\phi(z_f)), y)
    + \lambda_{\mathrm{tan}} \mathcal{L}_{\mathrm{tan}}
    + \lambda_{\mathrm{closure}} \mathcal{L}_{\mathrm{closure}}
    + \lambda_{\mathrm{ortho}}^f \mathcal{L}_{\mathrm{ortho}}^f
    + \lambda_{\mathrm{prox}}^f \mathcal{L}_{\mathrm{prox}}^f
    \]
    
    \STATE \COMMENT{
    $\mathcal{L}_{\mathrm{tan}}$: enforces $A z \in \ker \nabla_z y(z)$ (Prop. 1(ii)) \\
    $\mathcal{L}_{\mathrm{closure}}$: enforces approximate Lie closure $[\mathfrak{h}_z,\mathfrak{h}_z]\subset \mathfrak{h}_z$
    }
  \ENDWHILE

  \STATE Freeze $\{A_{f,k}\}$

  \STATE \textbf{Phase 2: Counterfactual Reasoning}
  \WHILE{not converged}
    \STATE Sample $(G, y) \sim \mathcal{D}$; $z \leftarrow f_\theta(G)$
    \STATE Sample target $y_{cf} \neq y$
    \STATE $t_{cf} \leftarrow g_\psi(z,\, y_{cf})$

    \IF{epoch $> 40$}
      \STATE $t_{cf} \leftarrow \mathrm{HardMask}(t_{cf})$
      \quad \COMMENT{keeps a single generator}
    \ENDIF

    \STATE $z_{cf} \leftarrow \exp\!\left(\sum_k t_{cf,k} A_{cf,k}\right) z$

    \STATE Compute $\mathcal{L}_{\mathrm{total}}$:
    \[
    \mathcal{L}_{ce}^{cf}
    + \lambda_{\mathrm{prox}}^{cf} \|z_{cf} - z\|^2
    + \lambda_{\mathrm{entropy}} \mathcal{H}(t_{cf})
    + \lambda_{\mathrm{ortho}} \mathcal{L}_{\mathrm{ortho}}^{cf}
    + \lambda_{\mathrm{adj}} \mathcal{L}_{\mathrm{adjoint}}
    \]

    \STATE Clip gradients to norm $1.0$
    \STATE Update $\{A_{cf,k}\}, \psi$
  \ENDWHILE
\end{algorithmic}
\end{algorithm}

\section{Proofs of all Theorems and Propositions}
\label{Appx: proofs}

In this section, we provide proofs of all theorems and propositions presented in the main paper, as well as the full statement and proof of Theorem \ref{Appdx: thm proximity bound monotonically tightens}.

\subsection{Proof of Theorem 1: Reductive Decomposition and Factored Group Action}
\label{Appdx: thm reductive}

We present the proof for Proposition \ref{thm:reductive} that was stated in Section \ref{sec:theory}.

\begin{proof}
\emph{(i)} Define $\Phi:\mathfrak h_z\times\mathfrak m_z\to G$ by $\Phi(X_{\rm fact},X_{\rm cf})=\exp(X_{\rm fact})\exp(X_{\rm cf})$. Since $d\exp_0=\mathrm{id}$, the differential at $(0,0)$ is $(Y_h,Y_m)\mapsto Y_h+Y_m$. Because $\mathfrak g=\mathfrak h_z\oplus\mathfrak m_z$, this is a linear isomorphism onto $\mathfrak g=T_eG$. By the inverse function theorem, $\Phi$ is a local diffeomorphism near $(0,0)$, which gives existence and uniqueness of~\eqref{eq:group-factorization} for $g$ near $e$.
 
\emph{(ii)} For any $g\in G$ and $Y\in\mathfrak g$,
$g\exp(Y)g^{-1}=\exp(\mathrm{Ad}_gY)$. Hence
\[
  \exp(X_{\rm fact})\exp(X_{\rm cf})=\exp\bigl(\mathrm{Ad}_{\exp X_{\rm fact}}X_{\rm cf}\bigr)\exp(X_{\rm fact}).
\]
Since $\mathrm{Ad}_{\exp X_{\rm fact}}=e^{\mathrm{ad}_{X_{\rm fact}}}$ and $\mathrm{ad}_{X_{\rm fact}}(\mathfrak m_z)\subseteq\mathfrak m_z$ by Equation \ref{eq:reductive-conditions}, we get $\mathrm{Ad}_{\exp X_{\rm fact}}X_{\rm cf}\in\mathfrak m_z$. Under Equation \ref{eq:reductive-conditions}, $\mathfrak h_z$ is a subalgebra and $\mathfrak m_z$ is $\mathrm{ad}(\mathfrak h_z)$-invariant, which is the definition of a reductive pair.
\end{proof}

\subsection{Proof of Proposition 1: Lie Algebra of the Label-Stabilizer}
\label{Appdx: proof prop label-stabilizer}
We present the proof for Proposition \ref{prop:lie-stabilizer} that was stated in Section \ref{sec:theory}.

\begin{proof}
\emph{(i)} This is Lemma \ref{lem:rank-one}.
 
\emph{(ii)} For $A\in\mathfrak h_z=\ker\ell_z$, $\nabla_z y(z)^\top(Az)=\ell_z(A)=0$.
 
\emph{(iii)} Assume $y$ is $C^2$ near $z$ (true for binary classification with a smooth
head). Taylor expansion gives
$y(\exp(X)z)-y(z)=\nabla_z y(z)^\top(\exp(X)z-z)+O(\|\exp(X)z-z\|^2)$, and
$\|\exp(X)z-z\|=O(\|X\|)$. Moreover,
$\nabla_z y(z)^\top(\exp(X)z-z)=\ell_z(X)+\nabla_z y(z)^\top(\exp(X)-I-X)z
=\ell_z(X)+O(\|X\|^2)$.
\begin{itemize}
  \item For $X\in\mathfrak h_z$, $\ell_z(X)=0$, so the change is $O(\|X\|^2)$.
  \item For $0\neq X\in\mathfrak m_z$, apply the same expansion to $tX$:
  $y(\exp(tX)z)-y(z)=t\,\ell_z(X)+O(t^2)$. Here $\ell_z(X)\neq0$ because
  $\mathfrak m_z\cap\ker\ell_z=\{0\}$.
\end{itemize}
For a linear head the Taylor remainder vanishes, giving the exact expression in
Section \ref{sec:stabilizer}.
\end{proof}

\subsection{Lemma \ref{lem:rank-one} Codimension-one Structure of the Label Differential}
\label{Appdx: hyperplane lemma}

\begin{assumption}[Non-degenerate group action]
\label{assump:nondegenerate-action}
There exists $A \in \mathfrak{g}$ such that $\nabla_z y(z)^\top (Az) \neq 0$.
\end{assumption}

\begin{lemma}[Codimension-one structure of the label differential]
\label{lem:rank-one}
Let $\ell_z(A) = \nabla_z y(z)^\top (Az)$.
If $\nabla_z y(z) \neq 0$ and the infinitesimal action is non-trivial, then $\ell_z$ is a nonzero linear functional on $\mathfrak{g}$.
Therefore,
\[
\dim \ker \ell_z = \dim \mathfrak{g} - 1,
\]
so $\ker \ell_z$ is a hyperplane in $\mathfrak{g}$.
\end{lemma}

\begin{proof}
The map $A \mapsto Az$ is linear, and $\nabla_z y(z)^\top (\cdot)$ is a linear functional on $\mathbb{R}^d$. Hence $\ell_z$ is linear on $\mathfrak{g}$.
By the non-degeneracy assumption (Assumption \ref{assump:nondegenerate-action}) that the infinitesimal action is not contained in $\ker(\nabla_z y(z)^\top)$, there exists $A_0 \in \mathfrak{g}$ such that
\[
\nabla_z y(z)^\top (A_0 z) \neq 0,
\]
so $\ell_z$ is not identically zero.

Since $\mathfrak{g}$ is finite-dimensional, the rank-nullity theorem implies
\[
\dim \ker \ell_z = \dim \mathfrak{g} - 1.
\]
\end{proof}

\subsection{Proof of Theorem \ref{thm:foliation}: Factual Orbits Foliate the Class Manifold}
\label{Appdx: thm foliation}

We present the proof for Theorem \ref{thm:foliation} that was stated in Section \ref{sec:theory}.

\begin{proof}[Proof of Theorem~\ref{thm:foliation}]
\emph{(i)} Since $\nabla_z y\neq0$ on the open set $\mathcal Z_y$, $y|_{\mathcal Z_y}$ is a submersion. By the regular level set theorem its level sets are embedded codimension-one submanifolds, and they form a smooth foliation (equivalently, the distribution $\ker dy$ is integrable). For linear $y$ they are parallel affine hyperplanes.
 
\emph{(ii)} Let $E(X)=\exp(X)z$ for $X\in\mathfrak h_z$. Then $dE_0(Y)=Yz=\rho_z(Y)$. If $\rho_z$ is injective on $\mathfrak h_z$, $E$ is an immersion at $0$, hence, restricted to a small ball, an embedding onto a submanifold of dimension $\dim\mathfrak h_z$. Its tangent space at $z$ is $\rho_z(\mathfrak h_z)\subseteq\ker\nabla_z y(z)^\top$ by Proposition~\ref{prop:lie-stabilizer}(ii), the tangent space of the leaf through $z$. A neighborhood of $z$ in the leaf has dimension $D-1$, so the image can contain one only if $\dim\mathfrak h_z=D-1$, i.e.,\ $\dim\mathfrak g=D$.
 
\emph{(iii)} Let $\alpha^*=\inf\{\alpha\in[0,1]:\hat y(\exp(\alpha B)z)\neq y\}$, which exists because the set contains $1$. Since $z$ has a strict margin, $\alpha^*>0$. By continuity of $\alpha\mapsto\exp(\alpha B)z$, every neighbourhood of $z^*=\exp(\alpha^*B)z$ contains path points with $\alpha<\alpha^*$, which lie in $\mathcal Z_y$, and path points with $\alpha\ge\alpha^*$ arbitrarily close to $\alpha^*$, which do not. Hence $z^*\in\partial\mathcal Z_y$.
\end{proof}

\subsection{Proof of Theorem \ref{thm:proximity_bound}: Latent Displacement Bound}
\label{Appdx: proof of proximity bound}

We provide the proof for Theorem \ref{thm:proximity_bound} that was stated in Section \ref{sec:theory}.

\begin{proof}[Proof of Theorem \ref{thm:proximity_bound}]

\begin{itemize}
    \item [(1.)] By block multiplication, $\tilde U\tilde V^\top=\sum_k t_kU_kV_k^\top=B$. By induction, $B^n=\tilde US^{n-1}\tilde V^\top$ for $n\ge1$, since $B^{n+1}=\tilde US^{n-1}(\tilde V^\top\tilde U)\tilde V^\top=\tilde US^n\tilde V^\top$. Therefore
    \[
      \exp(B)-I=\sum_{n\ge1}\frac{B^n}{n!}
      =\tilde U\Big(\sum_{n\ge1}\frac{S^{n-1}}{n!}\Big)\tilde V^\top
      =\tilde U\,\varphi(S)\,\tilde V^\top .
    \]
    The integral form follows from $\int_0^1\frac{s^n}{n!}\,ds=\frac{1}{(n+1)!}$.

    \item [(2.)] For the second term, by (1.) and sub-multiplicativity,
    \[
      \|z'-z\|_2=\|\tilde U\varphi(S)\tilde V^\top z\|_2
      \le\|\tilde U\|\,\|\varphi(S)\|\,\|\tilde V^\top z\|_2,
    \]
    and $\|\varphi(S)\|\le\sum_{n\ge0}\|S\|^n/(n+1)!=g(\|S\|)$. For the first term, $\|\exp(B)-I\|\le\sum_{n\ge1}\|B\|^n/n!=e^{\|B\|}-1$, so $\|z' -z\|_2\le\|z\|_2(e^{\|B\|}-1)$. Both bounds hold, hence so does their minimum.

    \item [(3.)] $\|B\|\le\|B\|_F\le\sum_k|t_k|\,\|A_k\|_F\le M\|t\|_1$. Substitute into the first term of (2.) and use that $e^x-1$ is increasing.
\end{itemize}

\end{proof}

\subsection{Proof of Theorem \ref{thm:sparsity}: Winner-Take-All Recovers the Minimum-Norm Generator}
\label{Appdx: proof sparsity}

We provide the proof for Theorem~\ref{thm:sparsity} that was stated in Section~\ref{sec:sparsity}.

\begin{proof}[Proof of Theorem~\ref{thm:sparsity}]
\textbf{Step 1: Scalar reduction.}
By Proposition~\ref{prop:lie-stabilizer}(ii)--(iii), $\mathfrak{m}_z$ is 
one-dimensional and directions in $\mathfrak{h}_z$ contribute zero to the 
classifier output $\ell_z$. Hence the first-order label-flip condition 
depends only on the projection of $\sum_k t_k A_{cf,k}$ onto $m$, reducing 
to the scalar constraint
\begin{equation}
    \Bigl|\sum_{k=1}^K t_k a_k\Bigr| \geq \theta.
    \label{eq:scalar-constraint}
\end{equation}

\textbf{Step 2: Architecture induces one-hot selection.}
As $\tau \to 0$, minimizing $\mathcal{L}_{\mathrm{entropy}}$ drives
$\mathrm{Softmax}(t_{cf}/\tau)$ toward a point mass. The hard
Gumbel-Softmax mask then projects the solution onto the corresponding
one-hot vector $t = s\,e_k$ for some $k \in [K]$ and scalar $s > 0$.

\textbf{Step 3: Minimization over one-hot vectors.}
For $t = s\,e_k$, constraint~\eqref{eq:scalar-constraint} becomes 
$|s||a_k| \geq \theta$, attained at equality with $|s_k^*| = \theta/|a_k|$. 
The corresponding latent displacement satisfies
\begin{equation}
    \|\Delta z\|_2 \;\approx\; |s_k^*|\,\|A_{cf,k}z\|_2 
    \;=\; \frac{\theta\,\|A_{cf,k}z\|_2}{|a_k|}.
\end{equation}
Minimizing over $k$ gives
\begin{equation}
    k^* = \arg\max_k \frac{|a_k|}{\|A_{cf,k}z\|_2}.
\end{equation}
This maximizer is unique under non-degenerate projections $\{a_k\}$.
\end{proof}

\subsection{Theorem \ref{thm:dynamic_proximity}: Proximity Bound Tightens Monotonically Over Training}
\label{Appdx: thm proximity bound monotonically tightens}

Theorem~\ref{thm:proximity_bound} bounds the latent displacement for fixed generators and coefficients. Theorem~\ref{thm:dynamic_proximity} describes how the displacement and its bounds behave as training converges. If the counterfactual transformation converges geometrically, then the displacement and its bounds converge geometrically, and each bound is dominated by an explicit envelope that decreases monotonically to its value at convergence. Lemma~\ref{lem:gd_geometric} gives a sufficient condition for geometric convergence. These are statements about latent displacement. They do not concern proximity to graphs, and they do not claim that the displacement itself decreases monotonically.
 
Fix an embedding $z$ and a target class. Let $B_n=\sum_k t_k^{(n)}A_{cf,k}^{(n)}$ denote the counterfactual transformation after training step $n$ (with the top-1 mask applied), let $d_n=\|\exp(B_n)z-z\|_2$ be its latent displacement, and let $b_n^{\mathrm{(i)}}=\|z\|_2(e^{\|B_n\|_2}-1)$ and $b_n^{\mathrm{(ii)}}=g(\mu_2(B_n))\,\|B_nz\|_2$ be the bounds of Theorem~\ref{thm:proximity_bound}(i)--(ii).
 
\begin{theorem}[Latent Displacement Along Training]
\label{thm:dynamic_proximity}
Suppose there are $B^*\in\mathbb R^{D\times D}$, $C\ge0$ and $\rho\in(0,1)$ such that
\begin{equation}
  \|B_n-B^*\|_2\le C\rho^n\qquad\text{for all } n\ge0 .
  \label{eq:geometric_B}
\end{equation}
Let $\beta=\|B^*\|_2+C$, and let $d^*$, $b^{*\mathrm{(i)}}$, $b^{*\mathrm{(ii)}}$ denote the
displacement and bounds evaluated at $B^*$. Then, for all $n\ge0$:
\begin{enumerate}
  \item[(a)] \emph{Displacement.} $|d_n-d^*|\le e^{\beta}\,\|z\|_2\,C\rho^n$.
  \item[(b)] \emph{First-order bound.}
  $|b_n^{\mathrm{(ii)}}-b^{*\mathrm{(ii)}}|\le L\,C\rho^n$ with
  $L=\bigl(g(\beta)+\beta\,g'(\beta)\bigr)\|z\|_2$.
  \item[(c)] \emph{Monotone envelopes.}
  \begin{align}
    d_n\;\le\; b_n^{\mathrm{(ii)}}&\;\le\; b^{*\mathrm{(ii)}}+L\,C\rho^n,
    \label{eq:envelope_ii}\\
    d_n\;\le\; b_n^{\mathrm{(i)}}&\;\le\;\|z\|_2\bigl(e^{\|B^*\|_2+C\rho^n}-1\bigr).
    \label{eq:envelope_i}
  \end{align}
  Both right-hand sides are strictly decreasing in $n$ and converge to
  $b^{*\mathrm{(ii)}}$ and $b^{*\mathrm{(i)}}$, respectively.
\end{enumerate}
\end{theorem}
 
\begin{lemma}[Sufficient condition for geometric convergence]
\label{lem:gd_geometric}
Let $\phi=(A_{cf,1},\dots,A_{cf,K},\psi)$ collect the counterfactual generators and the
coefficient-network parameters, and let $\mathcal L(\phi)$ be the Phase-2 objective after
the hard-mask epoch, with the deterministic top-1 mask. Suppose that on a closed ball
$\mathcal B=\{\phi:\|\phi-\phi^*\|\le R\}$ around a stationary point $\phi^*$:
\begin{itemize}
  \item $\mathcal L$ is twice continuously differentiable with
  $\lambda^*I\preceq\nabla^2\mathcal L(\phi)\preceq\lambda_{\max}I$ and $\lambda^*>0$;
  \item the selected generator is the same for all $\phi\in\mathcal B$.
\end{itemize}
Then full-batch gradient descent $\phi_{n+1}=\phi_n-\eta\nabla\mathcal L(\phi_n)$ with
$0<\eta\le2/(\lambda_{\max}+\lambda^*)$ and $\phi_0\in\mathcal B$ stays in $\mathcal B$ and
satisfies
\[
  \|\phi_n-\phi^*\|\le(1-\eta\lambda^*)^n\|\phi_0-\phi^*\|\le e^{-\eta\lambda^*n}\|\phi_0-\phi^*\| .
\]
Since $B_n$ is a Lipschitz function of $\phi$ on $\mathcal B$ (with constant $L_B$, say),
\eqref{eq:geometric_B} holds with $\rho=1-\eta\lambda^*$ and
$C=L_B\|\phi_0-\phi^*\|$.
\end{lemma}
 
The lemma describes idealized training: full-batch gradient descent in the coordinates
$(A,\psi)$ with a deterministic mask. In practice we use mini-batch Adam on the low-rank
factors $(U_k,V_k)$ with a straight-through Gumbel mask. Theorem~\ref{thm:dynamic_proximity}
itself only requires the geometric convergence~\eqref{eq:geometric_B}, which can be checked
empirically (Figure~\ref{fig: ood}).
 
\begin{proof}[Proof of Lemma~\ref{lem:gd_geometric}]
Since $\nabla\mathcal L(\phi^*)=0$ and $\mathcal B$ is convex, the mean-value form of the
gradient gives $\nabla\mathcal L(\phi_n)=\bar H_n(\phi_n-\phi^*)$ with
$\bar H_n=\int_0^1\nabla^2\mathcal L(\phi^*+s(\phi_n-\phi^*))\,ds$, and
$\lambda^*I\preceq\bar H_n\preceq\lambda_{\max}I$. Hence
$\phi_{n+1}-\phi^*=(I-\eta\bar H_n)(\phi_n-\phi^*)$. The eigenvalues of $I-\eta\bar H_n$
lie in $[1-\eta\lambda_{\max},\,1-\eta\lambda^*]$, and
$\eta\le2/(\lambda_{\max}+\lambda^*)$ implies $1-\eta\lambda_{\max}\ge-(1-\eta\lambda^*)$.
Therefore $\|I-\eta\bar H_n\|_2\le1-\eta\lambda^*$, so
$\|\phi_{n+1}-\phi^*\|\le(1-\eta\lambda^*)\|\phi_n-\phi^*\|$. In particular
$\phi_{n+1}\in\mathcal B$, and induction gives the claim, with
$1-x\le e^{-x}$ for the last inequality. On $\mathcal B$ the selected generator is fixed, so
$B_n=t_{k^*}(\phi_n)A_{cf,k^*}(\phi_n)$ is a smooth function of $\phi$ on a compact set, hence
Lipschitz.
\end{proof}
 
\begin{proof}[Proof of Theorem~\ref{thm:dynamic_proximity}]
By~\eqref{eq:geometric_B}, $\|B_n\|_2\le\beta$ for all $n$, and $\|B^*\|_2\le\beta$.
 
\emph{(a)} For square $X,Y$,
$e^X-e^Y=\int_0^1e^{sX}(X-Y)e^{(1-s)Y}ds$, so
$\|e^X-e^Y\|_2\le\|X-Y\|_2\,e^{\max(\|X\|_2,\|Y\|_2)}$. Hence
$|d_n-d^*|\le\|(e^{B_n}-e^{B^*})z\|_2\le e^{\beta}\|z\|_2\|B_n-B^*\|_2\le e^\beta\|z\|_2C\rho^n$.
 
\emph{(b)} By Weyl's inequality, $|\mu_2(B_n)-\mu_2(B^*)|\le\|B_n-B^*\|_2$, and both
log norms lie in $[-\beta,\beta]$. The function $g(x)=\int_0^1e^{sx}ds$ is increasing and
convex, so on $[-\beta,\beta]$ it is bounded by $g(\beta)$ and $g'(\beta)$-Lipschitz. Also
$\bigl|\|B_nz\|_2-\|B^*z\|_2\bigr|\le\|B_n-B^*\|_2\|z\|_2$ and $\|B_nz\|_2\le\beta\|z\|_2$.
Therefore
\begin{align*}
  |b_n^{\mathrm{(ii)}}-b^{*\mathrm{(ii)}}|
  &\le|g(\mu_2(B_n))-g(\mu_2(B^*))|\,\|B_nz\|_2+g(\mu_2(B^*))\,\bigl|\|B_nz\|_2-\|B^*z\|_2\bigr|\\
  &\le\bigl(\beta g'(\beta)+g(\beta)\bigr)\|z\|_2\,C\rho^n .
\end{align*}
 
\emph{(c)} The first inequalities in~\eqref{eq:envelope_ii}--\eqref{eq:envelope_i} are
Theorem~\ref{thm:proximity_bound}(ii) and (i) applied to $B_n$. The second inequality
in~\eqref{eq:envelope_ii} is (b). For~\eqref{eq:envelope_i}, use
$\|B_n\|_2\le\|B^*\|_2+\|B_n-B^*\|_2\le\|B^*\|_2+C\rho^n$ and that $e^x-1$ is increasing.
Both envelopes are strictly decreasing in $n$ because $\rho\in(0,1)$, and they converge as
stated because $C\rho^n\to0$.
\end{proof}
 
\subsection{Theorem \ref{thm:phase_ordering} with Proof: Two-Phase Ordering is Spectrally Necessary}
\label{Appdx: phase ordering}

\begin{theorem}[Two-Phase Ordering is Spectrally Necessary]
\label{thm:phase_ordering}
Let $H|_{\mathfrak{h}_z}$ and $H|_{\mathfrak{m}_z}$ denote the Hessian of the total training loss restricted to the factual and counterfactual subspaces respectively. Under the assumption that the GNN encoder is $G$-equivariant and the classification loss is $G$-invariant, the minimum curvatures satisfy:
\begin{equation}
    \lambda_{\min}(H|_{\mathfrak{h}_z}) \;\geq\; \lambda_{\min}(H|_{\mathfrak{m}_z}),
    \label{eq:spectral-ordering}
\end{equation}
with strict inequality whenever the decision boundary is non-degenerate. The characteristic convergence timescales satisfy $\tau_f \leq \tau_{cf}$, so factual generators converge no slower than counterfactual generators under
gradient flow. Furthermore, joint training of both generator sets introduces cross-subspace interference of magnitude:
\begin{equation}
    \epsilon_{\mathrm{interference}} \;\leq\;
\frac{\|H_{hm}\|_F}{\lambda_{\min}(H|_{\mathfrak{h}_z})}, \qquad
H_{hm} = \nabla^2_{A_f,\,A_{cf}}\mathcal{L}_{\mathrm{total}},
    \label{eq:interference}
\end{equation}
which vanishes when the subspaces are Hessian-orthogonal and is bounded away from zero in the joint training setup.
\end{theorem}

\paragraph{Preliminary: Irreducibility of $\mathfrak{h}_z$ and $\mathfrak{m}_z$.}

We first establish that $\mathfrak{h}_z$ and $\mathfrak{m}_z$ are irreducible as $G$-representations under the adjoint action $\mathrm{Ad}: G \to GL(\mathfrak{g})$, and that they are mutually non-isomorphic. This is required to apply Schur's lemma in Step 1 of the proof below.

\begin{lemma}[Irreducibility and Non-Isomorphism]
\label{lem:irreducible}
Under the non-degeneracy condition of Theorem~\ref{thm:phase_ordering}:
\begin{enumerate}
    \item $\mathfrak{m}_z$ is irreducible as a $G$-representation.
    \item $\mathfrak{m}_z$ and $\mathfrak{h}_z$ are mutually non-isomorphic.
    \item $\mathfrak{h}_z$ is irreducible under the Genericity Assumption (GA).
\end{enumerate}
\end{lemma}

\begin{proof}
\textit{(i)} By Lemma \ref{lem:rank-one}, $\mathfrak{h}_z$ has codimension one in 
$\mathfrak{g}$, so $\mathfrak{m}_z = \mathfrak{h}_z^\perp$ is one-dimensional. 
Every one-dimensional representation space is trivially irreducible.

\textit{(ii)} Since $\dim\mathfrak{m}_z = 1$ and $\dim\mathfrak{h}_z = 
\dim\mathfrak{g} - 1 \geq 1$, the two subspaces have strictly different 
dimensions and therefore cannot be isomorphic as $G$-representations.

\textit{(iii)} By the Genericity Assumption (GA) stated below.

\begin{assumption}[Genericity Assumption (GA)]
The adjoint action of $G$ on $\mathfrak{h}_z$ is irreducible, i.e., $\mathfrak{h}_z$ admits no proper nonzero $\mathrm{Ad}(G)$-invariant subspace.
\end{assumption}

This holds whenever the label-stabilizer subgroup $H^0_x$ is a simple Lie group, equivalently when $\mathfrak{h}_z$ is a simple Lie algebra. For generic GNN encoders with non-degenerate decision boundaries, the stabilizer subgroup does not decompose as a non-trivial direct product of smaller subgroups, so (GA) is generically satisfied. When (GA) fails, $H|_{\mathfrak{h}_z}$ further decomposes into irreducible blocks, and 
Theorem \ref{thm:phase_ordering} applies within each component; the curvature ordering $\lambda_{\min}(H|_{\mathfrak{h}_z}) \geq \lambda_{\min}(H|_{\mathfrak{m}_z})$ and the conclusion $\tau_f \leq \tau_{cf}$ are unaffected.
\end{proof}

\begin{proof}

\textbf{Step 1: Hessian block structure.}
The $G$-invariance of $\mathcal{L}$ implies $H\rho(g) = \rho(g)H$ for all $g \in G$, so $H$ commutes with the $G$-action on $\mathfrak{g}$. By Lemma~\ref{lem:irreducible}, $\mathfrak{g} = \mathfrak{h}_z \oplus \mathfrak{m}_z$ is a decomposition into non-isomorphic irreducible $G$-representations (under (GA)). By Schur's lemma, any $G$-equivariant endomorphism of a direct sum of non-isomorphic irreducibles is block-diagonal 
over that decomposition. Therefore:
\begin{equation}
    H = \begin{pmatrix} H|_{\mathfrak{h}_z} & 0 \\ 0 & H|_{\mathfrak{m}_z} 
    \end{pmatrix}.    
\end{equation}

The off-diagonal blocks vanish exactly because $\mathfrak{h}_z$ and $\mathfrak{m}_z$ carry distinct irreducible characters, so no $G$-equivariant map can send one to the other (Schur's lemma, non-isomorphic case).

\textit{Alternative argument (without (GA)).} Even without (GA), block structure follows directly from loss additivity. The total loss separates as $\mathcal{L}_{\mathrm{total}} = \mathcal{L}_{\mathrm{fact}}(\{A_{f,k}\}) + \mathcal{L}_{cf}(\{A_{cf,k}\}) + \lambda_5 \mathcal{L}_{\mathrm{adj}}$. In the limit $\mathcal{L}_{\mathrm{adj}} \to 0$ (enforced by training), there are no cross-terms between the factual and counterfactual generator 
parameters, so $H$ is exactly block-diagonal by additivity of second derivatives. This argument requires no representation-theoretic assumptions and holds whenever training has converged.

\textbf{Step 2: Curvature ordering.}
The factual subspace $\mathfrak{h}_z$ spans label-preserving directions, along which the classification loss $\mathcal{L}_{ce}$ is flat. However, the full training objective includes the latent displacement loss $\mathcal{L}_{\mathrm{prox}}$ and orthogonality loss $\mathcal{L}_{\mathrm{ortho}}$, which are strongly convex (positive definite Hessian) in the factual generator parameters. The factual generators are therefore trained against a positive-definite curvature contribution, giving $\lambda_{\min}(H|_{\mathfrak{h}_z}) \geq \lambda_p > 0$.

The counterfactual subspace $\mathfrak{m}_z$ spans directions that must cross the decision boundary. The margin loss $\mathcal{L}_{\mathrm{margin}}$ provides curvature in these directions, but only near the boundary; far from the boundary it saturates and contributes zero curvature. The effective minimum curvature $\lambda_{\min}(H|_{\mathfrak{m}_z})$ is therefore controlled by the density of training samples near the decision boundary, which is generically smaller than $\lambda_p$. 

\textbf{Step 3: Convergence timescales.}
By the standard analysis of linearized gradient flow (Appendix~\ref{Appdx: linear gradient flow}), the convergence timescale of subspace $\lambda$ is $\tau_\lambda = 1 / \lambda_{\min}(H_\lambda)$. The ordering $\lambda_{\min}(H|_{\mathfrak{h}_z}) \geq \lambda_{\min}(H|_{\mathfrak{m}_z})$ directly gives $\tau_f \leq \tau_{cf}$.

\textbf{Step 4: Interference bound.}
Under joint training with finite $\mathcal{L}_{\mathrm{adj}}$, the full 
Hessian acquires off-diagonal blocks:
\begin{equation}
    H_{\mathrm{joint}} = \begin{pmatrix} H|_{\mathfrak{h}_z} & H_{hm} \\ 
    H_{mh} & H|_{\mathfrak{m}_z} \end{pmatrix}, \qquad
    H_{hm} = \nabla^2_{A_f,\, A_{cf}}\mathcal{L}_{\mathrm{total}},
\end{equation}
where $H_{hm}$ vanishes exactly when $\mathcal{L}_{\mathrm{adj}} \to 0$ 
(established in Step~1). The gradient update for the factual generators 
under joint training receives the spurious cross-subspace contribution 
$H_{hm}\,\delta A_{cf}$. By sub-multiplicativity of the Frobenius norm 
and the curvature lower bound $\|H|_{\mathfrak{h}_z}\,\delta A_f\|_F 
\geq \lambda_{\min}(H|_{\mathfrak{h}_z})\|\delta A_f\|_F$, the relative 
interference satisfies:
\begin{equation}
    \epsilon_{\mathrm{interference}} 
    \;:=\; 
    \frac{\|H_{hm}\,\delta A_{cf}\|_F}{\|H|_{\mathfrak{h}_z}\,\delta A_f\|_F}
    \;\leq\;
    \frac{\|H_{hm}\|_F}{\lambda_{\min}(H|_{\mathfrak{h}_z})}.
\end{equation}
This vanishes as $\mathcal{L}_{\mathrm{adj}} \to 0$ and is bounded away 
from zero in joint training whenever $H_{hm} \neq 0$.
\end{proof}

\section{Factual Orbit Learning: Tangent Alignment and Locality}
\label{Appdx: factual orbit learning}

\begin{table}[t]
\centering
\caption{Loss terms in GLIDE's two-phase objective. Appendix \ref{Appdx: loss ablation} reports full ablation tables for all loss terms listed below.}
\label{tab:loss-terms}
\small
\begin{tabularx}{\columnwidth}{@{}lllcp{0.52\columnwidth}@{}}
\toprule
Term & Eq. & Theory & Phase & Function \\
\midrule
$\mathcal{L}_{ce}$
& --
& --
& 1
& Cross-entropy pressure driving $z_f$ into the correct class region \\

$\mathcal{L}^f_{tan}$
& Eq.~41
& Prop.~1(ii)
& 1
& Penalizes normal-direction motion; keeps factual generators tangent to the level set \\

$\mathcal{L}^f_{closure}$
& Eq.~42
& Prop.~1(i)
& 1
& Encourages bracket-closure, i.e.,\ a genuine Lie subalgebra rather than arbitrary directions \\

$\mathcal{L}^f_{prox}$
& Eq.~43
& --
& 1
& Keeps $z_f$ near $z$; prevents trivial large/global transformations from satisfying $\mathcal{L}_{ce}$ \\

$\mathcal{L}^f_{ortho}$
& Eq.~44
& Prop.~2 (factual)
& 1
& Discourages redundant/degenerate factual generators \\

\addlinespace

$\mathcal{L}_{margin}$
& Eq.~49
& Def.~3
& 2
& Pushes $z_{cf}$ across the boundary with confidence margin $\gamma$, not just barely across it \\

$\mathcal{L}_{prox}$
& Eq.~50
& Thm.~3
& 2
& Directly bounds $\lVert z_{cf}-z\rVert^2$, the quantity Thm.~3's proximity guarantee is stated about \\

$\mathcal{L}_{entropy}$
& Eq.~48
& Thm.~4
& 2
& Winner-take-all sparsity; drives $t_{cf}$ toward one-hot, enabling minimal-generator selection \\

$\mathcal{L}_{ortho}$
& Eq.~45
& Prop.~2
& 2
& Frobenius-orthogonality of CF generators; distinct generators induce distinct latent directions \\

$\mathcal{L}_{adj}$
& Eq.~47
& Prop.~3 / Thm.~1
& 2
& Penalizes $[A_{f,i},A_{cf,j}]$ falling outside $\mathfrak{m}_z$; drives the reductive pair $(\mathfrak{h}_z,\mathfrak{m}_z)$ \\
\bottomrule
\end{tabularx}
\end{table}

As introduced in Section~\ref{sec:factual orbit learning}, we incorporate losses that enforce that factual generators lie in the tangent space of the decision boundary and generate locally stable orbits.

\paragraph{Tangent alignment.}
To ensure that factual generators preserve the predicted label to first order, we enforce alignment with the decision boundary via
\begin{equation}
\mathcal{L}_{\mathrm{tan}}^f 
= \sum_i \bigl( \nabla_z y(z)^\top (A_{f,i} z) \bigr)^2,
\end{equation}
which penalizes motion in the normal direction and encourages each generator to lie in the kernel of the linearized decision functional $\ell_z$.

\paragraph{Lie closure.}
To promote a coherent stabilizer structure, we encourage the generators to form an approximate Lie subalgebra:
\begin{equation}
\mathcal{L}_{\mathrm{closure}}^f 
= \sum_{i,j} \left\| [A_{f,i}, A_{f,j}] - \mathrm{proj}_{\mathrm{span}\{A_{f,k}\}}([A_{f,i}, A_{f,j}]) \right\|_F^2.
\end{equation}
This enforces closure under the Lie bracket, ensuring that the learned directions are stable under composition.

\paragraph{Proximity.}
Finally, we enforce that factual transformations remain in a local neighborhood of the input:
\begin{equation}
\mathcal{L}_{\mathrm{prox}}^f = \|z_f - z\|_2^2,
\end{equation}
which prevents trivial global transformations and ensures the learned orbit approximates a local symmetry of the decision region.

\paragraph{Orthogonality.}
For numerical stability, we optionally include an orthogonality regularizer
\begin{equation}
\mathcal{L}_{\mathrm{ortho}}^f = \sum_{i \neq j} \|A_{f,i}^\top A_{f,j}\|_F^2,
\end{equation}
which discourages degenerate or redundant generators but is not required for the theoretical guarantees.

\section{Counterfactual Learning Losses}
\label{Appdx: cf loss}

As introduced in Section \ref{sec: cf phase 2}, our total counterfactual objective includes an orthogonality loss, adjoint loss, sparsity loss and a margin-based label flip loss, as defined below.

\subsection{Orthogonality Loss and Independence of Counterfactual Directions}
\label{sec:independence}

We define 
\begin{equation}
    \mathcal{L}_{\mathrm{ortho}} = \sum_{i \neq j} \|A_{cf,i}^\top A_{cf,j}\|_F^2.
\end{equation}

For explanations to be concise and non-redundant, the counterfactual generators should induce locally independent directions of motion in $\mathcal{Z}$. Since orthogonality of generator matrices in $\mathfrak{g}$ does not imply orthogonality of their induced motions on a specific $z \in \mathcal{Z}$, we must establish the stronger condition under which distinct generators provably explore distinct explanatory directions on the data.

\begin{proposition}[Orthogonal Generators Yield Locally Independent Directions]
\label{prop:independence}
Suppose $\langle A_i, A_j \rangle_F = \Tr(A_i^\top A_j) = 0$ for all $i \neq j$ (Frobenius orthogonality). Then the latent displacement vectors $\{A_k z\}_{k=1}^K$ are mutually near-orthogonal in $\mathbb{R}^D$, with
\begin{equation}
  |\langle A_i z, A_j z \rangle| \leq \|A_i^\top A_j\|_F \|z\|_2^2 = 0.
\label{eq:orthogonality-bound}
\end{equation}
In particular, the directions $\{A_k z / \|A_k z\|_2\}$ are linearly independent whenever $A_k z \neq 0$ for all $k$.
\end{proposition}

\begin{proof}[Proof of Proposition~\ref{prop:independence}]
By the Cauchy-Schwarz inequality for Frobenius inner products, $|\langle A_i z, A_j z \rangle| = |z^\top A_i^\top A_j z| \leq \|A_i^\top A_j\|_F \|z\|_2^2$. Under Frobenius orthogonality, $\Tr(A_i^\top A_j) = 0$; however, note that $A_i^\top A_j$ may not be zero even when $\Tr(A_i^\top A_j) = 0$. For a stronger independence guarantee, we enforce the stronger condition $\|A_i^\top A_j\|_F = 0$, i.e., $A_i^\top A_j = 0$, via the orthogonality loss $\mathcal{L}_{\mathrm{ortho}} = \sum_{i \neq j} \|A_i^\top A_j\|_F^2$. Under this condition, equation~\eqref{eq:orthogonality-bound} gives $\langle A_i z, A_j z \rangle = 0$, establishing mutual orthogonality in
$\mathcal{Z}$. Linear independence follows because a set of mutually orthogonal non-zero vectors is linearly independent.
\end{proof}

Proposition~\ref{prop:independence} justifies the orthogonality loss $\mathcal{L}_{\mathrm{ortho}}$ not merely as a regularization heuristic but as a condition that guarantees the generators explore structurally distinct explanatory directions. Without this, multiple generators could discover redundant perturbations, violating the conciseness requirement of counterfactual explanations.

\subsection{Adjoint Loss and Adjoint Consistency of the Decomposition}
\label{sec:adjoint}

The reductive condition $[\mathfrak{h}_z, \mathfrak{m}_z] \subseteq \mathfrak{m}_z$ (Proposition~\ref{thm:reductive}) is not automatically satisfied by the learned generators. We introduce an adjoint regularization loss that enforces it in Proposition \ref{prop:adjoint}.

\begin{proposition}[Adjoint Regularization Enforces Reductive Structure]
\label{prop:adjoint}
Define the adjoint inconsistency of the learned factual generators $\{A_{f,k}\}$ and counterfactual generators $\{A_{cf,k}\}$ as
\begin{equation}
  \mathcal{L}_{\mathrm{adj}} =
    \sum_{i,j} \left\| \mathrm{proj}_{\mathfrak{h}_z}([A_{f,i}, A_{cf,j}]) \right\|_F^2,
  \label{eq:adjoint-loss}
\end{equation}
where $\mathrm{proj}_{\mathfrak{h}_z}$ denotes projection onto the span of $\{A_{f,k}\}$. Minimizing $\mathcal{L}_{\mathrm{adj}} \to 0$ is a necessary and sufficient condition for the learned decomposition to satisfy the reductive condition $[\mathfrak{h}_z, \mathfrak{m}_z] \subseteq \mathfrak{m}_z$.
\end{proposition}

\begin{proof}
The reductive condition requires $[A_{f,i}, A_{cf,j}] \in \mathfrak{m}_z$ for all $i, j$, equivalently $\mathrm{proj}_{\mathfrak{h}_z}([A_{f,i}, A_{cf,j}]) = 0$. Since $\|\cdot\|_F^2$ is a norm, this condition holds for all $i, j$ if and only if the sum in~\eqref{eq:adjoint-loss} is zero. Minimizing $\mathcal{L}_{\mathrm{adj}}$ over the generator parameters therefore drives the decomposition toward the reductive structure required by Proposition~\ref{thm:reductive}, making the factorization~\eqref{eq:group-factorization} increasingly exact as training progresses.
\end{proof}

\subsection{Sparsity Loss} To recover the minimal-norm counterfactual generator 
\label{appdx: sparsity loss}
(Theorem~\ref{thm:sparsity}), we apply a temperature-scaled Softmax to $t_{cf}$ and minimize the entropy:
\begin{equation}
  \mathcal{L}_{\mathrm{entropy}} = -\frac{1}{B} \sum_{b=1}^B \sum_{k=1}^K
    P(t_{cf}^{(k)}) \log P(t_{cf}^{(k)}),
\end{equation}
where $P(t_{cf}^{(k)}) = \mathrm{Softmax}(t_{cf}/\tau)_k$. After epoch 40, we apply a hard Gumbel-Softmax mask, collapsing to the winning generator.

\subsubsection{Top-1 Generator Sparsity}
\label{Apdx: sufficeincy and sparsity}

\begin{table}[ht]
\centering
\caption{Top-1 sparsity of counterfactual explanations from \methodname. Results are mean $\pm$ std over 10 runs. Higher is better.}
\label{tab:top1_sparsity}
\resizebox{\textwidth}{!}{
\begin{tabular}{lccccc}
\toprule
 & \textbf{BA\_2Motifs} & \textbf{MUTAG} & \textbf{PROTEINS} & \textbf{NCI1} & \textbf{AIDS} \\
\midrule
Top-1 Sparsity ($\uparrow$) & $0.91 \pm 0.08$ & $0.88 \pm 0.09$ & $0.79 \pm 0.29$ & $0.75 \pm 0.25$ & $0.86 \pm 0.33$\\
\bottomrule
\end{tabular}
}
\end{table}

Generator selection statistics confirm that the winner-take-all mechanism converges to a dominant generator ($\geq 75\%$ selection rate for $k^*$ across datasets), consistent with Theorem~\ref{thm:sparsity}. This indicates that a single Lie algebra direction suffices to characterize the model's decision boundary crossing, providing an interpretable and concise counterfactual explanation.

\subsection{Margin Loss}
\label{appdx: margin loss} 
We use a margin-based label flip loss to ensure the counterfactual penetrates the decision boundary:
\begin{equation}
  \mathcal{L}_{\mathrm{margin}} = \mathbb{E}\!\left[
    \max\!\left(0,\; \gamma - (\mathrm{logit}_{y_{cf}} -
    \mathrm{logit}_y)\right)\right],
\end{equation}
where $\gamma > 0$ controls the required decision margin.

\subsection{Proximity Loss}
\label{appdx: prox loss} 
We define the proximity loss as
\begin{equation}
    \mathcal{L}_{\mathrm{prox}} = \|z_{cf} - z\|_2^2.
\end{equation}
This penalizes latent displacement; Theorem~\ref{thm:proximity_bound} bounds the same quantity.

\section{Factual and Counterfactual Loss Ablations}
\label{Appdx: loss ablation}

Tables \ref{tab:fid minus ablation} and \ref{tab:fid plus ablation} show the loss term ablation results for all factual loss terms in GLIDE. Tables \ref{tab:cf validity ablation} and \ref{tab:cf proximity ablation} show the loss term ablation results for all counterfactual loss terms in GLIDE.

\begin{table}[t!]
\centering
\caption{Fid- results across datasets and loss ablations. All loss terms are important. Full GLIDE loss has the best performance.}
\label{tab:fid minus ablation}
\begin{tabular}{lccccc}
\toprule
Dataset & Full GLIDE Loss & -$\mathcal{L}_{closure}$ & -$\mathcal{L}_{ortho}$ & -$\mathcal{L}_{prox}$ & -$\mathcal{L}_{tan}$ \\\midrule
AIDS        & $\mathbf{0.95 \pm 0.01}$ & $0.93 \pm 0.01$ & $0.94 \pm 0.00$ & $0.92 \pm 0.01$ & $0.93 \pm 0.01$ \\
BA\_2Motifs & $\mathbf{1.00 \pm 0.00}$ & $1.00 \pm 0.00$ & $1.00 \pm 0.00$ & $1.00 \pm 0.00$ & $1.00 \pm 0.00$ \\
MUTAG       & $\mathbf{0.98 \pm 0.10}$ & $0.94 \pm 0.01$ & $0.94 \pm 0.01$ & $0.93 \pm 0.01$ & $0.94 \pm 0.01$ \\
NCI1        & $\mathbf{0.78 \pm 0.04}$ & $0.75 \pm 0.01$ & $0.76 \pm 0.00$ & $0.75 \pm 0.01$ & $0.76 \pm 0.00$ \\
PROTEINS    & $\mathbf{0.83 \pm 0.02}$ & $0.71 \pm 0.02$ & $0.69 \pm 0.02$ & $0.71 \pm 0.01$ & $0.70 \pm 0.03$ \\
\bottomrule
\end{tabular}
\end{table}

\begin{table}[t!]
\centering
\caption{Fid+ results across datasets and loss ablations. All loss terms are important. Full GLIDE loss has the best performance.}
\label{tab:fid plus ablation}
\begin{tabular}{lccccc}
\toprule
Dataset & Full GLIDE Loss & -$\mathcal{L}_{closure}$ & -$\mathcal{L}_{ortho}$ & -$\mathcal{L}_{prox}$ & -$\mathcal{L}_{tan}$ \\
\midrule
AIDS        & $0.05 \pm 0.01$ & $\mathbf{0.01 \pm 0.01}$ & $\mathbf{0.01 \pm 0.00}$ & $0.02 \pm 0.00$ & $\mathbf{0.01 \pm 0.00}$ \\
BA\_2Motifs & $\mathbf{0.00 \pm 0.00}$ & $0.00 \pm 0.00$ & $0.00 \pm 0.00$ & $0.00 \pm 0.00$ & $0.00 \pm 0.00$ \\
MUTAG       & $\mathbf{0.02 \pm 0.01}$ & $0.02 \pm 0.00$ & $0.02 \pm 0.01$ & $0.02 \pm 0.01$ & $0.02 \pm 0.00$ \\
NCI1        & $\mathbf{0.00 \pm 0.00}$ & $0.00 \pm 0.00$ & $0.00 \pm 0.00$ & $0.00 \pm 0.00$ & $0.00 \pm 0.00$ \\
PROTEINS    & $\mathbf{0.04 \pm 0.01}$ & $0.04 \pm 0.01$ & $0.05 \pm 0.02$ & $0.04 \pm 0.02$ & $0.05 \pm 0.01$ \\
\bottomrule
\end{tabular}
\end{table}

\begin{table}[t!]
\centering
\caption{Counterfactual validity results across datasets and loss ablations. All loss terms are important. Full GLIDE loss has the best performance.}
\label{tab:cf validity ablation}
\resizebox{\textwidth}{!}{
\begin{tabular}{lcccccc}
\toprule
Dataset & Full GLIDE Loss & -$\mathcal{L}_{adj}$ & -$\mathcal{L}_{entropy}$ & -$\mathcal{L}_{margin}$ & -$\mathcal{L}_{ortho}$ & -$\mathcal{L}_{prox}$ \\\midrule
AIDS        & $\mathbf{0.97 \pm 0.05}$ & $0.49 \pm 0.35$ & $0.95 \pm 0.05$ & $0.54 \pm 0.32$ & $0.89 \pm 0.07$ & $0.71 \pm 0.31$ \\
BA\_2Motifs & $\mathbf{1.00 \pm 0.00}$ & $0.68 \pm 0.45$ & $0.71 \pm 0.41$ & $1.00 \pm 0.00$ & $0.83 \pm 0.24$ & $0.50 \pm 0.41$ \\
MUTAG       & $\mathbf{0.99 \pm 0.00}$ & $0.77 \pm 0.04$ & $0.42 \pm 0.01$ & $0.63 \pm 0.14$ & $0.53 \pm 0.16$ & $0.66 \pm 0.16$ \\
NCI1        & $\mathbf{0.88 \pm 0.01}$ & $0.20 \pm 0.01$ & $0.21 \pm 0.01$ & $0.20 \pm 0.01$ & $0.20 \pm 0.01$ & $0.21 \pm 0.01$ \\
PROTEINS    & $\mathbf{0.91 \pm 0.14}$ & $0.81 \pm 0.16$ & $0.66 \pm 0.03$ & $0.84 \pm 0.13$ & $0.74 \pm 0.12$ & $0.75 \pm 0.15$ \\
\bottomrule
\end{tabular}
}
\end{table}

\begin{table}[t!]
\centering
\caption{Counterfactual proximity results across datasets and loss ablations. All loss terms are important. Full GLIDE loss has the best performance.}
\label{tab:cf proximity ablation}
\resizebox{\textwidth}{!}{
\begin{tabular}{lcccccc}
\toprule
Dataset & Full GLIDE Loss & $-\mathcal{L}_{adj}$ & $-\mathcal{L}_{entropy}$ & $-\mathcal{L}_{margin}$ & $-\mathcal{L}_{ortho}$ & $-\mathcal{L}_{prox}$ \\
\midrule
AIDS        & $\mathbf{3.11 \pm 0.31}$ & $3.27 \pm 0.16$ & $3.48 \pm 0.22$ & $3.28 \pm 0.13$ & $3.25 \pm 0.22$ & $3.43 \pm 0.09$ \\
BA\_2Motifs & $\mathbf{2.74 \pm 1.94}$ & $4.54 \pm 0.24$ & $4.63 \pm 0.06$ & $4.71 \pm 0.33$ & $4.46 \pm 0.08$ & $4.57 \pm 0.28$ \\
MUTAG       & $\mathbf{2.07 \pm 0.21}$ & $2.02 \pm 0.09$ & $2.00 \pm 0.06$ & $2.93 \pm 0.07$ & $2.00 \pm 0.14$ & $2.03 \pm 0.02$ \\
NCI1        & $\mathbf{1.38 \pm 0.12}$ & $1.76 \pm 0.37$ & $2.08 \pm 0.11$ & $1.54 \pm 0.13$ & $1.54 \pm 0.09$ & $2.18 \pm 0.29$ \\
PROTEINS    & $\mathbf{1.30 \pm 1.84}$ & $1.61 \pm 0.07$ & $1.59 \pm 0.09$ & $1.59 \pm 0.02$ & $1.55 \pm 0.05$ & $1.69 \pm 0.05$ \\
\bottomrule
\end{tabular}
}
\end{table}

Each loss supports a distinct aspect of the method and removing any one lowers performance somewhere, confirming all are necessary rather than redundant. Removing a counterfactual loss consistently lowers CF Validity, and removing a factual loss consistently lowers Fid-, so local manifold consistency (tangency, closure, orthogonality, proximity) is doing real work, not just adding regularization noise. For counterfactuals, entropy is most important for exploration/escaping local minima (its removal produces some of the largest validity drops, e.g. MUTAG); orthogonality stabilizes optimization and enforces the independence conditions of Proposition ~\ref{prop:independence}; proximity removal hurts both CF proximity and CF validity together, consistent with it having dual function as an optimization stabilizer, not just a post-hoc bound; adjoint-loss removal gives the most consistent large validity drops, direct empirical evidence that enforcing the reductive condition matters in practice.

Note that even in cases when ablating a given loss may lead to slight apparent improvement in model behavior, each loss contributes to a desired property enforcing our latent structure. Our total composite loss most effectively balances all of these performance and property guarantees necessary for optimal performance.

\section{Symmetry discovery via Lie algebra parameterization}
\label{Appdx: Lie related work}

As mentioned in the main paper, a key distinction of our work is supervised disentanglement. We highlight main differences in our approach: (i) Augerino~\citep{benton2020learninginvariancesneuralnetworks} and LieGAN~\citep{yang2023generativeadversarialsymmetrydiscovery} optimize unsupervised objectives (invariance of the augmentation distribution or the data distribution, respectively), making them insensitive to the classifier's decision boundary; our margin-based orbit loss derives the learning signal directly from the prediction task. (ii) LaLiGAN~\citep{yang2024latentspacesymmetrydiscovery} operates in latent space as we do, but learns a single undifferentiated symmetry group for generative reconstruction rather than the factual/counterfactual decomposition that explainability requires. (iii) LieGG~\citep{moskalev2023lieggstudyinglearnedlie} extracts symmetries post-hoc from a frozen model, whereas our generators are trained on a frozen encoder in the same post-hoc manner, but are the primary object of interest rather than a diagnostic tool. We therefore occupy a distinct position. We are the first framework to learn a disentangled Lie algebra decomposition supervised by classification margin, and to deploy the two resulting subalgebras as factual and counterfactual explanations of GNN predictions.

\subsection{LieGAN and Augerino+ as Factual Explainers}
\label{Appdx: factual baseline details}

LieGAN~\citep{yang2023generativeadversarialsymmetrydiscovery} and Augerino$^+$~\citep{benton2020learninginvariancesneuralnetworks} are methods for symmetry-discovery. We adapt them for explainability.

\subsection{Shared adaptation: latent-space transfer.}
Rather than operating on raw graphs, we apply both baselines in the latent space of $f_\theta$. After the encoder warmup stage (Stage~0), we extract embedding--label pairs $\{(z_i, y_i)\}$ where $z_i = f_\theta(G_i) \in \mathbb{R}^d$, and train each baseline on this dataset. Both baselines learn a skew-symmetric generator basis
$\{A_{f,k^*}\}_{k=1}^K$ and are augmented with the same $\ell_1$ sparsity penalty $\lspa\|A_{f,k^*}\|_1$ and Lie algebra regularization $\llie\,\mathcal{R}_{\mathrm{Lie}}$ used in Phase~1, enabling a controlled comparison of inductive biases alone.

\subsubsection{LieGAN}
\label{subsec: liegan}
LieGAN trains one generator per class $c \in \mathcal{Y}$ via an adversarial objective: the generator learns to transform embeddings such that a discriminator cannot distinguish transformed from real class-$c$
samples. The resulting generator parametrizes the orbit map
\begin{equation}
    z \;\mapsto\;
    \exp\!\Bigl(\sum_{k} \theta_k\, A_{f,k^*}\Bigr)z,
    \qquad
    \theta_k \sim \mathcal{N}(0, \sigma^2),
    \label{eq:liegan-orbit}
\end{equation}
which constitutes LieGAN's factual explanation for class $c$.

\subsubsection{Augerino+}
\label{subsec: augerino}
Augerino additionally learns a distribution over group coefficients $p(\boldsymbol{\theta}) = \mathcal{N}(\boldsymbol{\mu}, \mathrm{diag}(\boldsymbol{\sigma}^2))$ alongside the generator basis, maximizing the invariance of the classifier's output under samples from that distribution. The training objective is
\begin{equation}
    \mathcal{L}_{\mathrm{Aug}^+}
    \;=\;
    \mathbb{E}_{\boldsymbol{\theta}}\bigl[
        \mathcal{L}_{\mathrm{CE}}\bigl(f_c(z'),\, y\bigr)
    \bigr]
    \;+\;
    \llie\,\mathcal{R}_{\mathrm{Lie}}
    \;+\;
    \lspa\,\|A_{f,k^*}\|_1
    \;-\;
    \tfrac{1}{2}\textstyle\sum_k \log \sigma_k,
    \label{eq:augerino-loss}
\end{equation}
where the final term is an entropy bonus that encourages the distribution to widen. At evaluation time the factual orbit is computed deterministically at $\boldsymbol{\theta} = \boldsymbol{\mu}$: $z' = \exp\!\bigl(\sum_k \mu_k A_{f,k^*}\bigr)z$.

\subsubsection{Unified evaluation}
\label{subsec: unified eval}
The generators learned by each baseline are injected into \methodname\ in place of the factual generator parameters and evaluated with four metrics. Let $\boldsymbol{t} = \mathrm{coef\_net}([z,\, \mathbf{e}_{\bar{y}}])$ denote the predicted generator coefficients, and $k^* = \arg\max_k |t_k|$ the index of the top (most active) generator.
We define two complementary fidelity scores following the sufficiency/necessity decomposition of~\citep{yuan2021explainabilitygraphneuralnetworks}. $\mathrm{Fid}^-$ (sufficiency) measures the mean target-class probability when only the top generator is applied,
\begin{equation}
    \mathrm{Fid}^-
    \;=\;
    \mathbb{E}_G\Bigl[
        p_{\bar{y}}\!\bigl(f_c(z^-)\bigr)
    \Bigr],
    \quad
    z^- = g\!\bigl(\boldsymbol{t}^-\bigr)z,
    \quad
    t^-_k = \begin{cases} t_k & k = k^* \\ 0 & \text{otherwise,} \end{cases}
    \label{eq:fid-minus}
\end{equation}
quantifying how much of the factual explanation is carried by the single most explanatory generator. $\mathrm{Fid}^+$ (necessity) measures the drop in target-class probability when the top generator is removed,
\begin{equation}
    \mathrm{Fid}^+
    \;=\;
    \mathbb{E}_G\Bigl[
        p_{\bar{y}}\!\bigl(f_c(z)\bigr)
        -
        p_{\bar{y}}\!\bigl(f_c(z^+)\bigr)
    \Bigr],
    \quad
    z^+ = g\!\bigl(\boldsymbol{t}^+\bigr)z,
    \quad
    t^+_k = \begin{cases} 0 & k = k^* \\ t_k & \text{otherwise,} \end{cases}
    \label{eq:fid-plus}
\end{equation}
quantifying how much the explanation degrades without the top generator. Here $g(\boldsymbol{t}) = \exp\!\bigl(\sum_k t_k A_{f,k^*}\bigr)$ and $p_{\bar{y}}(f_c(\cdot))$ denotes the softmax probability of class
$\bar{y}$. Accuracy reports the standard classification accuracy of $f_c$ on the original embeddings, confirming encoder parity across methods. Proximity measures the mean $\ell_2$ displacement $\mathbb{E}[\|z' - z\|_2]$, and subspace alignment
\begin{equation}
    \mathrm{Align}(A,B)
    \;=\;
    \frac{1}{r}\sum_{i=1}^{r}\cos\theta_i(A,B),
    \qquad
    r = \min(\mathrm{rank}(A),\,\mathrm{rank}(B)),
    \label{eq:subspace-align}
\end{equation}
measures whether the two methods recover the same symmetry directions.

\subsubsection{Key distinction from \methodname}
\label{subsec: distinction from glide}
Both baselines discover symmetries without an explicit coupling to the classifier's decision boundary.  LieGAN maximizes adversarial realism and Augerino$^+$ minimizes the task loss on augmented samples, encouraging the classifier to be indifferent to the transformation. Our Phase~1 instead directly maximizes the classification margin at the transformed embedding,
\begin{equation}
    \mathcal{L}_{\mathrm{margin}}
    \;=\;
    \mathbb{E}\Bigl[
        \max\bigl(0,\;\gam - \Delta_f(z', y)\bigr)
    \Bigr]
    \;+\;
    \llie\,\mathcal{R}_{\mathrm{Lie}},
    \label{eq:phase1-loss}
\end{equation}
actively pulling transformed embeddings into the class region rather than flattening the loss surface around $z$ or maximizing realism. An orbit that maximizes adversarial realism or invariance need not stay within the class region; one trained to preserve margin is explicitly penalized for leaving it. This distinction is directly measurable via $\mathrm{Fid}^+$, and results for all methods are reported in Table~\ref{tab:factual_results}.

\subsection{Degeneracy of LieGAN and Augerino+ Baselines}
\label{Appdx: degeneracy}

LieGAN~\citep{yang2023generativeadversarialsymmetrydiscovery} and Augerino$^+$~\citep{benton2020learninginvariancesneuralnetworks} are symmetry-discovery methods, not explainers. We adapted them for comparison since no other symmetry-based explainers exist; however, as Table 10 shows, their fidelity metrics reflect degenerate solutions rather than meaningful explanations, since neither method is trained with a downstream classification objective. Table \ref{tab:degeneracy} shows that even though the fidelity metrics for these methods are desirable at surface level, they are actually degenerate/ trivial solutions. This naturally arises because these methods are not trained with the downstream classification objective; they are frameworks for symmetry-discovery as previously stated.

\begin{table}[t]
\centering
\caption{Degeneracy analysis for unsupervised factual explanation baselines on BA-2Motifs. Both LieGAN and Augerino$^+$ learn near-zero generator matrices, producing group elements within $10^{-3}$ of the identity and orbit radii below $10^{-3}$. The resulting $\mathrm{Fid}^- \approx 1.0$ reflects the trivial fact that the identity transformation preserves every class label, not a meaningful factual explanation. \methodname\ avoids this collapse by construction as the margin loss requires the orbit to move $z$ into (and explore) the class manifold. We bold the values for GLIDE because they are non-degenerate.}
\label{tab:degeneracy}
\setlength{\tabcolsep}{8pt}
\resizebox{\textwidth}{!}{
\begin{tabular}{lccc}
\toprule
\textbf{Metric} & \textbf{LieGAN} & \textbf{Augerino$^+$} & \textbf{\methodname} \\
\midrule
\multicolumn{4}{l}{Generator geometry} \\[2pt]
\midrule
Mean $\|A_{f,k^*}\|_F$ ($\uparrow$)                          & $0.4271 \pm 0.1348$ & $0.4530 \pm 0.0825$ & $\textbf{0.9837} \pm \textbf{0.0176}$ \\
Top-generator weight fraction ($\uparrow$)                   & $0.0402 \pm 0.0008$ & $0.0219 \pm 0.0001$ & $\textbf{0.2561} \pm \textbf{0.0843}$ \\
\midrule
\multicolumn{4}{l}{Orbit triviality} \\[2pt]
\midrule
Mean $\|g(\boldsymbol{t})z - z\|_2$ ($\uparrow$)                      & $0.0026 \pm 0.0010$ & $0.0000 \pm 0.0000$ & $\textbf{4.4411} \pm \textbf{0.4365}$ \\
Mean $\|\exp(\textstyle\sum_k t_k A_{f,k^*}) - I\|_F$ ($\uparrow$)    & $0.0049 \pm 0.0018$ & $0.0000 \pm 0.0000$ & $\textbf{1.4862} \pm \textbf{0.0779}$ \\
\midrule
\multicolumn{4}{l}{Factual explanation quality} \\[2pt]
\midrule
$\mathrm{Fid}^-$ $\uparrow$                        & $0.9984 \pm 0.0010$ & $0.9957 \pm 0.0017$    & \textbf{$\textbf{1.0000} \pm \textbf{0.0000}$} \\
$\mathrm{Fid}^+$ $\downarrow$                      & $0.0000 \pm 0.0000$ & $0.0000 \pm 0.0000$    & \textbf{$\textbf{0.0000} \pm \textbf{0.0000}$} \\
\bottomrule
\end{tabular}}
\vspace{4pt}
\begin{minipage}{\linewidth}
\small
\textit{Note:}
$\|A_{f,k^*}\|_F$ is the mean Frobenius norm of learned generator matrices. $\|g(\boldsymbol{t})z - z\|_2$ is the mean $\ell_2$ orbit radius in latent space. $\|\exp(\cdot) - I\|_F$ measures distance of the group element from the identity. Top-generator weight fraction is $\max_k|t_k| / \sum_k|t_k|$; a value near 1 indicates a single generator dominates. 
\end{minipage}
\end{table}

\section{Counterfactual Baseline Details}
\label{Appdx: cf baseline details}

We describe specifically how we implemented and/or adapted each counterfactual explainer baseline in the following section. 

\subsection{Shared metrics}
\label{subsec: shared metrics}
CF Fidelity measures the fraction of test graphs for which a valid counterfactual is produced,
\begin{equation}
    \mathrm{CF\text{-}Fid}
    \;=\;
    \mathbb{E}_G\bigl[
        \mathbf{1}\bigl[f_\theta(G') \neq f_\theta(G)\bigr]
    \bigr].
    \label{eq:cf-fidelity}
\end{equation}
CF Proximity measures latent displacement in the latent space of the same frozen encoder for every method,
\begin{equation}
    \mathrm{CF\text{-}Prox}=\mathbb{E}_G\bigl[\|f_\theta(G')-f_\theta(G)\|_2\bigr],
    \label{eq:cf-proximity}
\end{equation}
computed over valid counterfactuals. For baselines, $G'$ is the generated graph, re-encoded by $f_\theta$. For \methodname, $f_\theta(G')$ is replaced by the latent counterfactual $z'=\exp\!\bigl(\sum_k t_k A_{cf,k}\bigr)z$. No graph-space edit distance is used.

\subsection{Shared adaptation.}
\label{subsec: shared adaptation}
In each case we make the minimal adaptation required. The internal GNN is replaced by a frozen wrapper around $f_\theta$ that exposes whatever interface the baseline requires, so that the same model is being explained
across all methods. 

\subsection{CLEAR}
\label{subsec: clear}
CLEAR~\citep{ma2022cleargenerativecounterfactualexplanations} generates counterfactual graphs via a VAE that conditions on a causal confounder $u$.
Our datasets have no native confounder, so we run the $u$-free ablation (equivalent to CLEAR's CVAE variant), setting $u = \mathbf{0}$. The training objective is a three-term ELBO,
\begin{equation}
    \mathcal{L}_{\mathrm{CLEAR}}
    \;=\;
    D_{\mathrm{KL}}\!\bigl(q(z \mid G, \bar{y})\,\|\,p(z)\bigr)
    \;+\;
    \beta_x\,d_x(X, \hat{X})
    \;+\;
    \beta_a\,d_a(A, \hat{A})
    \;+\;
    \alpha\,\mathcal{L}_{\mathrm{CE}}\bigl(f_\theta(G'),\, \bar{y}\bigr),
    \label{eq:clear-loss}
\end{equation}
where the CF loss term is activated after an initial warm-up phase to allow the VAE to stabilize before the prediction signal is introduced.

\subsection{GCFExplainer}
\label{subsec: gcfexplainer}
GCFExplainer~\citep{kosan2022globalcounterfactualexplainergraph} produces a global counterfactual summary $\mathcal{S} = \{G'_1, \ldots, G'_k\}$ via an importance-guided vertex reinforced random walk over the graph edit space, rather than one CF
per input. We evaluate it in two modes. For per-instance metrics, each test graph $G_i$ is assigned its nearest summary graph by embedding distance,
\begin{equation}
    G'_i
    \;=\;
    \arg\min_{G' \in \mathcal{S}}\;
    \bigl\|f_\theta(G_i) - f_\theta(G')\bigr\|_2,
    \label{eq:gcf-nearest}
\end{equation}
after which CF Fidelity, Proximity, and Sparsity are computed as above. We additionally report summary-level coverage,
\begin{equation}
    \mathrm{Coverage}
    \;=\;
    \frac{1}{|\mathcal{G}_0|}
    \sum_{G \in \mathcal{G}_0}
    \mathbf{1}\!\bigl[\min_{G' \in \mathcal{S}} d(G, G') \leq \theta\bigr],
    \label{eq:gcf-coverage}
\end{equation}
measuring the fraction of class-0 input graphs covered by the summary within distance threshold $\theta$, and mean frequency, which measures how consistently the random walk reinforces the same counterfactuals.

\subsection{D4Explainer}
\label{subsec: d4}
D4Explainer~\citep{chen2023d4explainerindistributiongnnexplanations} uses a score-based diffusion model to denoise perturbed adjacency matrices toward counterfactual graphs. The training loss combines a weighted BCE denoising term and a counterfactual prediction term,
\begin{equation}
    \mathcal{L}_{\mathrm{D4}}
    \;=\;
    \mathcal{L}_{\mathrm{diff}}(\sigma)
    \;+\;
    \alpha_{\mathrm{cf}}\,\mathcal{L}_{\mathrm{cf}},
    \label{eq:d4-loss}
\end{equation}
where $\sigma$ is the noise level sampled during training. 

\subsection{Key distinction from \methodname}
\label{subsec: cf distinct from glide}
All four baselines generate counterfactuals in input space, producing a modified graph $G'$ for each test instance (or a global summary in the case of GCFExplainer). This provides directly interpretable edge-level explanations but requires either graph reconstruction from a VAE (CLEAR~\citep{ma2022cleargenerativecounterfactualexplanations}), a global random walk (GCFExplainer~\citep{kosan2022globalcounterfactualexplainergraph}), or a separate diffusion network (D4Explainer~\citep{chen2023d4explainerindistributiongnnexplanations}). \methodname\ instead applies a single learned group transformation in latent space, $z' = \exp\!\bigl(\sum_k t_k A_{f,k^*}\bigr)z$, which is shared across all test graphs of a given class and requires no graph reconstruction. The generator basis $\{A_{f,k^*}\}$ provides a class-level geometric explanation of which directions in latent space correspond to class membership, rather than a per-instance list of edge modifications. Results for all baselines are reported in Table~\ref{tab:counterfactual_results}.

\subsection{Additional Ablations}
\label{Appdx: CF ablations}
We add two additional baselines: (1) A raw gradient-ascent counterfactual: $z' = z + \nu \cdot \nabla_z(logit_{y_cf} - logit_y)$, iterated with the same step budget as the coefficient network in GLIDE, with no group/ exponential-map structure and no generator basis; and (2) an ungrounded low-rank perturbation ablation of our own architecture: identical generator parameterization $A_k = U_kV_k^T$ and coefficient network $g_\psi$, but with the exponential-map update $z' = exp(\sum t_k A_k)z$ replaced by a simple additive update $z' = z + \sum t_k(A_kz)$, and with $L_{ortho}/ L_{adj}$ (the closure/ reductive-structure losses) removed. Both run with encoder and factual generators frozen, all five datasets. This will isolate the contribution of  the group-exponential parameterization itself and the reductive-decomposition/ closure losses, while holding the low-rank architecture fixed Both perform substantially worse than GLIDE (Tables \ref{tab:cf_abaltions_validity} and \ref{tab:cf_abaltions_proximity}), providing direct empirical support for the necessity of the Lie-theoretic structure.

The results are presented in Tables \ref{tab:cf_abaltions_validity} and \ref{tab:cf_abaltions_proximity}. (1) shows significantly worse proximity (2-10x) and (2) a degraded validity/proximity trade-off vs. full GLIDE, giving empirical support for the necessity of the Lie-theoretic structure over any low-rank latent method.

\begin{table}[t]
\centering
\caption{Counterfactual validity across datasets. Values are mean $\pm$ standard deviation over 3 runs. Higher is better.}
\label{tab:cf_abaltions_validity}
\begin{tabular}{lccc}
\toprule
Dataset & Ablation (1) & Ablation (2) & GLIDE \\
\midrule
BA\_2Motifs
    & $0.21 \pm 0.07$
    & $0.91 \pm 0.12$
    & $\mathbf{1.00 \pm 0.00}$ \\

MUTAG
    & $0.56 \pm 0.15$
    & $0.68 \pm 0.47$
    & $\mathbf{0.99 \pm 0.00}$ \\

PROTEINS
    & $0.74 \pm 0.01$
    & $0.82 \pm 0.12$
    & $\mathbf{0.91 \pm 0.14}$ \\
    
NCI1
    & $0.20 \pm 0.06$
    & $0.19 \pm 0.03$
    & $\mathbf{0.88 \pm 0.01}$ \\

AIDS
    & $0.88 \pm 0.03$
    & $0.89 \pm 0.01$
    & $\mathbf{0.97 \pm 0.05}$ \\
\bottomrule
\end{tabular}
\end{table}

\begin{table}[t]
\centering
\caption{Counterfactual proximity across datasets. Values are mean $\pm$ standard deviation over 3 runs. Lower is better. $^\star$ denotes that the CF proximity is trivially low, and as reflected in the CF validity score, does not produce valid counterfactuals.}
\label{tab:cf_abaltions_proximity}
\begin{tabular}{lccc}
\toprule
Dataset & Ablation (1) & Ablation (2) & GLIDE \\
\midrule
BA\_2Motifs
    & $4.68 \pm 0.23$
    & $4.70 \pm 0.04$
    & $\mathbf{2.74 \pm 1.94}$ \\

MUTAG
    & $8.03 \pm 0.14$
    & $8.50 \pm 0.05$
    & $\mathbf{2.07 \pm 0.21}$ \\

PROTEINS
    & $5.33 \pm 0.06$
    & $0.57 \pm 0.01^\star$
    & $\mathbf{1.30 \pm 1.84}$ \\
    
NCI1
    & $0.22 \pm 0.01$
    & $0.05 \pm 0.04^\star$
    & $\mathbf{1.38 \pm 0.12}$ \\

AIDS
    & $5.32 \pm 0.08$
    & $5.73 \pm 0.04$
    & $\mathbf{3.11 \pm 0.31}$ \\
\bottomrule
\end{tabular}
\end{table}

\section{Empirical Validation Details}
\label{Appdx: empirical validation details}

This appendix provides the complete experimental protocols, extended analyses, and diagnostic results supporting the compressed validation summary in Section~\ref{sec:empirical_validation}.

\subsection{Validation of Proposition 1 Assumptions}
\label{Appdx: prop 1 validation}

We empirically validate all three assumptions for Proposition 1. Below we provide testable diagnostics for each of the conditions, empirically validating that they are satisfied in our setting. 

Non-degeneracy ($\nabla_z y(z) \neq 0$): Across all datasets, there are no degenerate test samples and across datasets, the mean gradient norm is listed in Table \ref{tab: prop 1 validation}, confirming that this condition always holds in the empirical setting.

Faithfulness (injectivity of $\rho_z: A \to Az$): The mean empirical rank of the Jacobian $[A_1z, \cdots, A_Kz]$ across all test samples for all datasets is full-rank (k=4; Table \ref{tab: prop 1 validation}).

Local transitivity ($\rho_z(\mathfrak{h}_z = T_zZ_y$): In the Appendix \ref{Appdx:boundary_details} surface-check protocol tests, for every recovered boundary point $z^\star$, whether $\hat{y}(z^\star + \epsilon v) \neq \hat{y}(z^\star - \epsilon v)$ along the dominant generator direction. This is a necessary condition for $z^\star$ to lie on $\delta Z_y$ rather than merely near it. All 200 recovered points on BA-2Motifs pass this test (100\%). We repeated this test across all datasets and obtained the following results: the transitivity pass rate for MUTAG is 99\%, for AIDS 95\%, for NCI1 89\%, and for PROTEINS 76\%. The PROTEINS pass rate (73\%) is lower, reflecting genuinely irregular decision-boundary geometry in that dataset. This is consistent with PROTEINS being the hardest classification task among the datasets. $\alpha^\star$ remains low across all datasets. Therefore, the underlying local transitivity assumption holds empirically (see Appendix \ref{Appdx:boundary_details}).

\begin{table}[t]
\centering
\caption{Assumption checks across three independent runs, empirically validating Proposition 1 assumptions on all datasets. Non-degeneracy reports the mean gradient norm $\|\nabla f\|$, local transitivity reports the fraction satisfying the local transitivity condition, and mean $\alpha^\star$ reports the mean normalized boundary displacement.}
\label{tab: prop 1 validation}
\begin{tabular}{lcccc}
\toprule
Dataset 
& Non-degeneracy: $\mathrm{mean}(\|\nabla f\|)$
& Local transitivity
& Mean $\alpha^\star$ \\
\midrule
BA-2Motifs
& $1.7110 \pm 0.0515$
& $100.0\% \pm 0.0\%$
& $0.198 \pm 0.049$ \\

MUTAG
& $4.0412 \pm 0.2642$
& $98.9\% \pm 0.7\%$
& $0.492 \pm 0.019$ \\

PROTEINS
& $1.8099 \pm 0.1018$
& $75.6\% \pm 3.8\%$
& $0.186 \pm 0.120$ \\

NCI1
& $3.4943 \pm 0.0267$
& $88.9\% \pm 1.7\%$
& $0.321 \pm 0.454$ \\

AIDS
& $2.6152 \pm 0.0842$
& $94.6\% \pm 2.1\%$
& $0.463 \pm 0.015$ \\

\bottomrule
\end{tabular}
\end{table}

\subsection{Validation of Theorem~\ref{thm:foliation}: Full Boundary Analysis}
\label{Appdx:boundary_details}

\begin{figure}[t!]
    \centering
    \includegraphics[width=\textwidth]{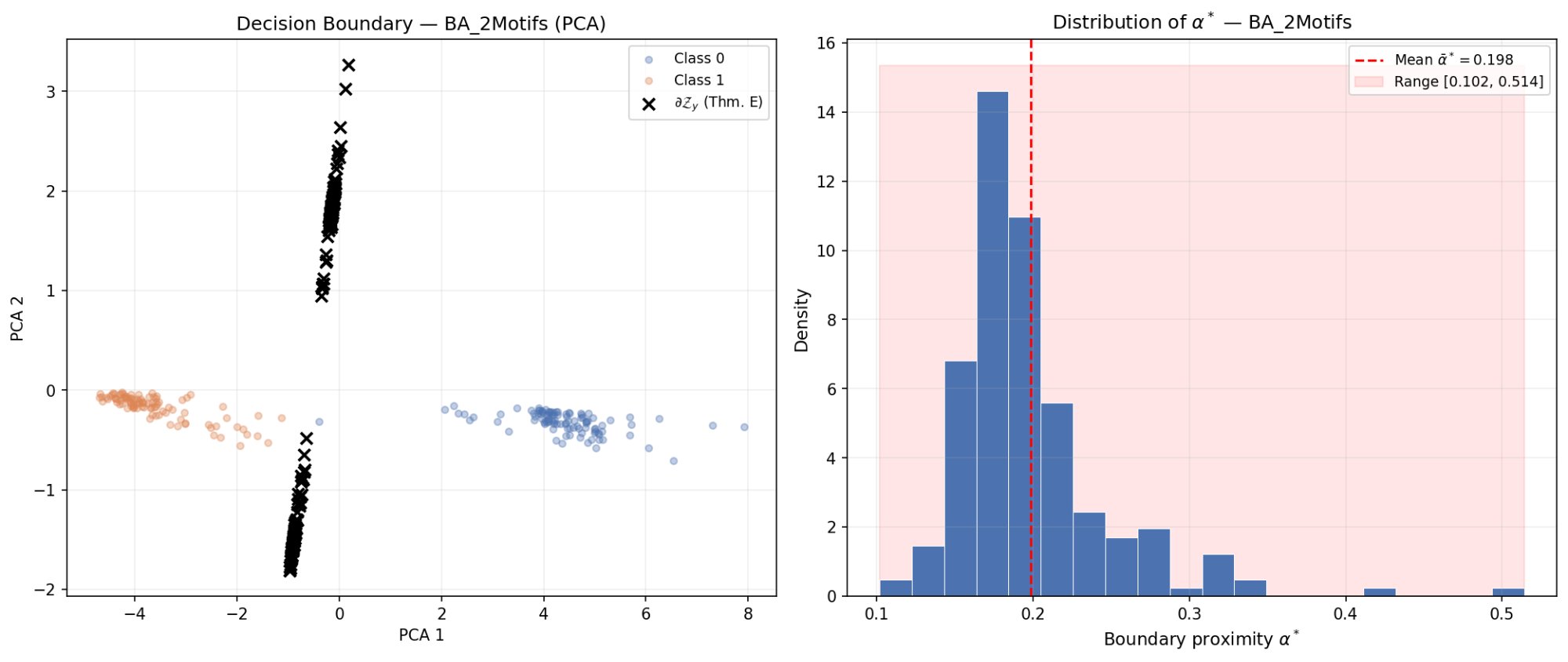}
    \caption{\textbf{Decision boundary as counterfactual leaf space.}
    \textit{Left:} PCA projection with recovered boundary points $\partial\mathcal{Z}_y$ (black crosses, $n=200$) confirms Thm.~\ref{thm:foliation}.
    \textit{Right:} Distribution of $\alpha^*$ (mean $0.198$, range $[0.102, 0.514]$); the smooth, unimodal shape confirms leaves vary continuously rather than clustering discretely, consistent with the smooth foliation of Theorem~\ref{thm:foliation}.}
    \label{fig:decision_boundary}
\end{figure}

\paragraph{Binary search procedure}
For each test sample $z$ we apply the trained coefficient network $g_\psi(z, y_\mathrm{cf})$ to obtain the full predicted transformation matrix $B = \sum_k t_{cf,k} A_{cf,k}$. We then binary search over $\alpha \in [0,1]$ (20 iterations, tolerance $10^{-4}$) to find the minimal $\alpha^*$ such that $\hat{y}(\exp(\alpha^* B)\cdot z) = y_\mathrm{cf} \neq \hat{y}(z)$. The point $z^* = \exp(\alpha^* B)\cdot z$ is treated as a sample on the decision boundary $\partial\mathcal{Z}_y$. We apply this procedure to all 200 BA-2Motifs test samples and project the resulting boundary points into two dimensions via PCA alongside the original embeddings.
 
\paragraph{Surface-check protocol}
To verify that recovered points lie on the boundary surface rather than merely near it, we apply the following test to each $z^*$: let $v = A_{cf,k^*}z^*/\|A_{cf,k^*}z^*\|_2$ be the dominant generator direction, and check whether $\hat{y}(z^* + \epsilon v) \neq \hat{y}(z^* - \epsilon v)$ for $\epsilon = 0.05$. A point on $\partial\mathcal{Z}_y$ must satisfy this condition; a point that drifted close to the boundary by chance need not. All 200 recovered points pass this test (100\% verification rate), providing direct empirical evidence that the counterfactual leaves trace $\partial\mathcal{Z}_y$ exactly as Theorem~\ref{thm:foliation} claims.

\paragraph{Extended analysis of $\alpha^*$ distribution.}
The distribution of $\alpha^*$ values (Figure~\ref{fig:decision_boundary}, right) is strongly right-skewed and tightly concentrated: the mode falls near $\alpha^* \approx 0.18$, over 80\% of samples satisfy $\alpha^* \leq 0.30$, and the hard ceiling at $\alpha^* = 0.514$ confirms no sample requires more than half the full predicted transformation to reach the boundary. This structure admits a clean geometric interpretation under Theorem~\ref{thm:foliation}: leaves near the boundary correspond to small $\alpha^*$ values, while leaves deeper in the class interior correspond to larger $\alpha^*$. The smooth, unimodal shape confirms these leaves are continuously nested rather than discretely clustered, consistent with the smooth foliation guaranteed (Theorem~\ref{thm:foliation} proof). If counterfactual flows were geometrically arbitrary rather than constrained by Lie group structure, the boundary samples would be distributed diffusely across the latent space; the observed geometric coherence is a direct consequence of all trajectories being confined to the same algebraic manifold.

\paragraph{Results on all datasets.}
We report in Table \ref{tab: prop 1 validation} the mean $\alpha^\star$ (Theorem 2 validation) for all datasets, showing that the underlying local transitivity assumption holds empirically. Please see Appendix \ref{Appdx: prop 1 validation} for full discussion of $\alpha^\star$.

\subsection{Validation of Theorem 3: Latent Displacement Guarantees}
\label{Appdx:proximity_bound}

Table~\ref{tab:displacement-bounds} compares, on each test graph, the observed latent displacement $\|z'-z\|_2$ of the counterfactual move with the bounds of Theorem~\ref{thm:proximity_bound}. All bounds are evaluated at the coefficients actually applied (including the top-1 mask), and all hold on every test graph of every run.

\providecommand{\mq}[3]{\begin{tabular}[t]{@{}c@{}}$#1$\\[-1pt]{\scriptsize$[#2,\,#3]$}\end{tabular}}
\begin{table}[t]
\centering
\caption{Observed latent displacement versus the bounds of
Theorem~\ref{thm:proximity_bound}: (i) $\|z\|_2(e^{M\|t\|_1}-1)$,
(ii) $g(\mu_2(B))\|Bz\|_2$, (iii) $g(\mu_2(S))\|\tilde U\|_2\|\tilde V^\top z\|_2$. For each
run we take the median over test graphs, and report the median over 10 runs with the
interquartile range below it, because bound values are heavy-tailed across runs. The
last row is the ratio of the observed displacement to the smallest bound (1 = tight).}
\label{tab:displacement-bounds}
\small
\setlength{\tabcolsep}{4pt}
\begin{tabular}{@{}lccccc@{}}
\toprule
 & BA-2Motifs & MUTAG & PROTEINS & NCI1 & AIDS \\
\midrule
Observed $\|z'-z\|_2$ & \mq{5.80}{4.82}{7.35} & \mq{3.77}{3.18}{4.62} & \mq{2.89}{2.72}{3.28} & \mq{2.34}{2.21}{2.37} & \mq{1.77}{1.67}{1.81} \\
First order $\|Bz\|_2$ & \mq{80.5}{55.1}{103} & \mq{26.1}{11.4}{29.6} & \mq{11.2}{7.44}{12.6} & \mq{10.1}{6.57}{11.3} & \mq{9.60}{9.20}{11.2} \\
\midrule
(i) worst case & \mq{2{\cdot}10^{9}}{4{\cdot}10^{5}}{10^{13}} & \mq{4{\cdot}10^{7}}{4{\cdot}10^{4}}{10^{8}} & \mq{2{\cdot}10^{10}}{4{\cdot}10^{7}}{9{\cdot}10^{12}} & \mq{3{\cdot}10^{18}}{7{\cdot}10^{8}}{10^{30}} & \mq{8{\cdot}10^{4}}{1{\cdot}10^{4}}{4{\cdot}10^{5}} \\
(ii) log-norm & \mq{1139}{94}{2{\cdot}10^{4}} & \mq{297}{53}{749} & \mq{1914}{137}{2{\cdot}10^{5}} & \mq{10^{13}}{3{\cdot}10^{5}}{2{\cdot}10^{18}} & \mq{53.2}{24.1}{88.0} \\
(iii) low-rank & \mq{2228}{984}{4842} & \mq{213}{64}{504} & \mq{236}{66}{326} & \mq{299}{107}{3340} & \mq{41.5}{28.8}{63.8} \\
\midrule
$\mu_2(B)$ & \mq{3.69}{0.65}{6.64} & \mq{3.94}{1.55}{4.53} & \mq{6.95}{3.65}{12.4} & \mq{25.3}{7.10}{40.9} & \mq{2.37}{1.45}{3.59} \\
$\mu_2(S)$ & \mq{4.18}{3.15}{5.40} & \mq{2.62}{1.53}{3.06} & \mq{3.00}{2.26}{3.44} & \mq{4.29}{2.54}{5.73} & \mq{1.91}{1.62}{2.33} \\
$\max\mathrm{Re}\,\lambda(S)$ & $0$ & $0$ & $0$ & $0$ & $0$ \\
\midrule
Observed / tightest & $\mq{2.74}{1.43}{4.05}$ & $\mq{2.07}{1.93}{2.21}$ & $\mq{1.30}{0.06}{2.54}$ & $\mq{1.38}{1.30}{1.46}$ & $\mq{3.11}{2.90}{3.32}$ \\ 
\bottomrule
\end{tabular}
\end{table}
 
\paragraph{Tightness of the bounds.}
The worst-case bound (i) grows like $e^{\|B\|}$ and is vacuous on every dataset ($10^{4}$--$10^{18}$). Bounds (ii) and (iii) replace this exponent by the logarithmic norms $\mu_2(B)$ and $\mu_2(S)$, which tightens the bound by 3--16 orders of magnitude. Bound (iii) is the robust one. $\mu_2(S)$ stays between 1.9 and 4.3 in the median run on every dataset. $\mu_2(B)$ is large and variable on some datasets (median 25 on NCI1), which makes bound (ii) loose there, although (ii) is tighter than (iii) on BA-2Motifs. In the median run, the tightest bound is within a factor of about 18 (AIDS) to 170 (BA-2Motifs) of the observed displacement. The bounds therefore capture the correct order of growth but are not numerically tight.
 
The exact displacement is available in closed form from Theorem~\ref{thm:proximity_bound}(iii), through a $Kr\times Kr$ matrix function, and it is what Table~\ref{tab:counterfactual_results} reports.
 
\paragraph{Displacement needed to reach the boundary.}
The boundary-recovery procedure of Appendix~\ref{Appdx:boundary_details} gives a second,
bound-free view of locality. The scaling factor $\alpha^*$ is a normalized measure of the transformation magnitude required to reach the boundary: $\alpha^* = 1$ corresponds to the full predicted transformation $B$, whose proximity to $z$ is measured by the effective $B$-norm. On BA-2Motifs, the effective $B$-norm is $8.845$ and the mean $z$-norm is $3.282$. Applying Theorem~\ref{thm:proximity_bound} with these values gives an upper bound on $\|z^* - z\|_2$ for the boundary point. Since $\bar{\alpha}^* = 0.198$, the observed displacement at the boundary is approximately $19.8\%$ of the full transformation, well within the theoretical envelope. For MUTAG, the mean boundary displacement is $\approx 49.2\%$ of the full transformation; PROTEINS is $\approx 18.6\%$; NCI1 is $\approx 32.1\%$; and AIDS is $\approx 46.3\%$.
 
\begin{figure}[ht]
    \centering
    \includegraphics[width=0.75\textwidth]{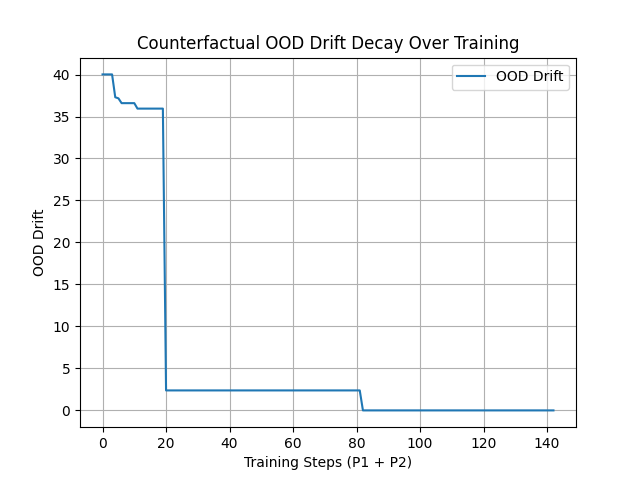}
    \caption{Latent displacement $\|z'-z\|_2$ over training on BA-2Motifs (Phase 1:
    factual moves; Phase 2: counterfactual moves; validation set).}
    \label{fig: ood}
\end{figure}

\paragraph{Displacement along training.}
Figure~\ref{fig: ood} shows the latent displacement over training. In the notation of Theorem~\ref{thm:dynamic_proximity}, the displacement settles to its limiting value $d^*$ as the counterfactual transformation converges. The theorem guarantees a monotonically decreasing envelope, not a monotone curve; transient increases of $d_n$ are compatible with it.
 
\subsection{Theorem~\ref{thm:phase_ordering}: Spectral Validation Details}
\label{Appdx:phase_ordering}
 
\paragraph{Experimental setup.}
To isolate generator convergence dynamics from encoder dynamics, the encoder $f_\theta$ is trained to convergence in Stage 0 and then frozen before Phase 1 begins; generators are reinitialized to random matrices prior to starting Phase 1. Freezing the encoder is essential because it ensures that the orbit loss curvature reflects only the generator dynamics, so fitted exponential decay rates are not contaminated by the simultaneous convergence of the encoder.

\begin{figure}[ht]
  \centering
  \includegraphics[width=\linewidth]{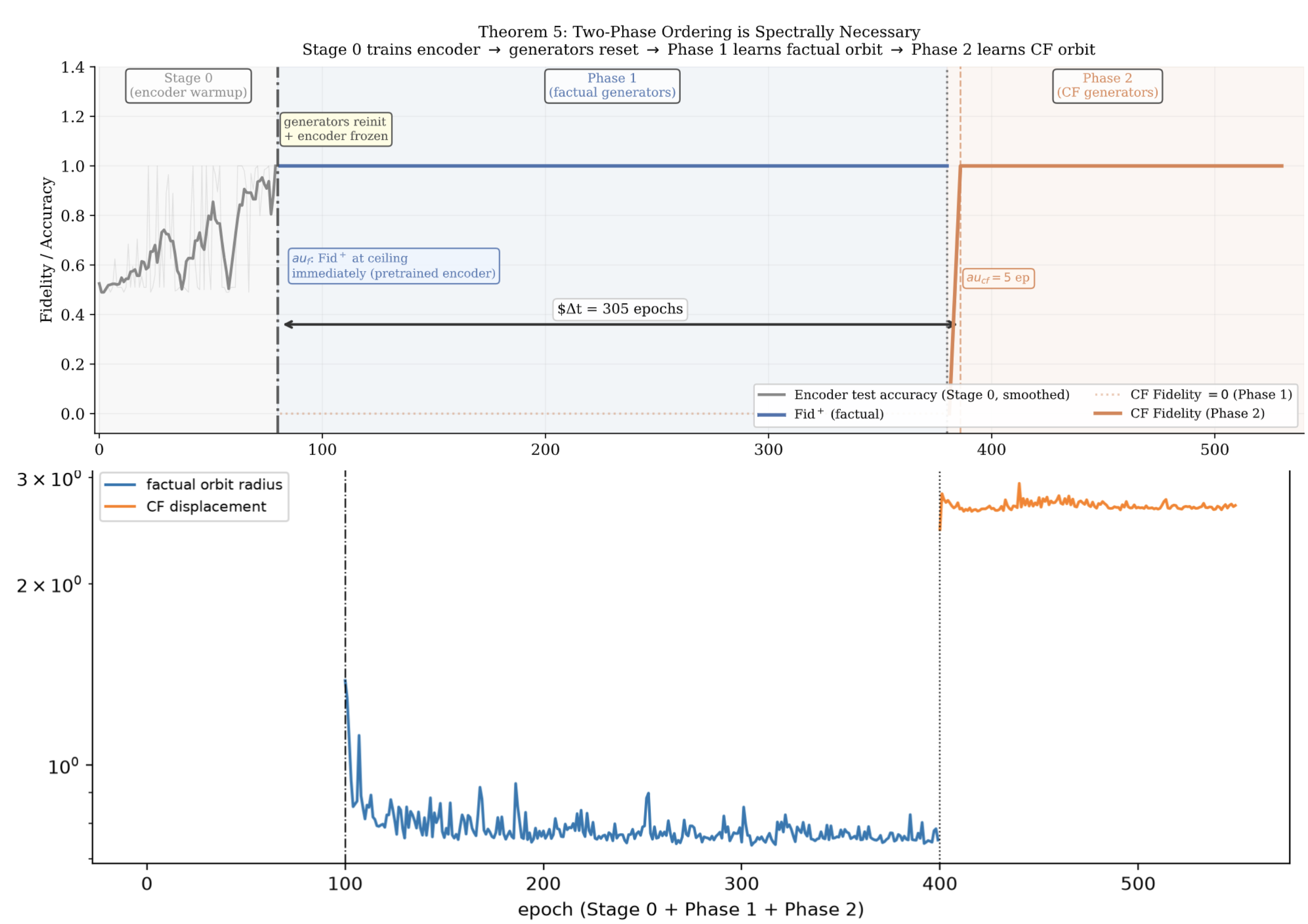}
  \caption{Empirical validation of Theorem~\ref{thm:phase_ordering}
    (Two-Phase Ordering is Spectrally Necessary).
    \emph{Top:} Stage~0 (grey) trains the encoder to perfect accuracy; generators are the reinitialized and the encoder frozen (dash-dot line). Phase~1 (blue) trains factual generators: $\mathrm{Fid}^+$ reaches its ceiling immediately ($\tau_f \approx 0$, given the pretrained encoder). Phase~2 (orange) trains CF generators: CF Fidelity rises to $1.000$ within $\tau_{cf} = 5$ epochs.
    \emph{Bottom:} Factual orbit radius contracts during Phase~1 as generators converge to the minimum-norm orbit satisfying the margin (Theorem~\ref{thm:proximity_bound}); CF orbit radius grows in Phase~2 as counterfactual generators learn to traverse the decision boundary.
  }
  \label{fig:theorem5}
\end{figure}

\begin{figure}[ht]
  \centering
  \includegraphics[width=0.5\linewidth]{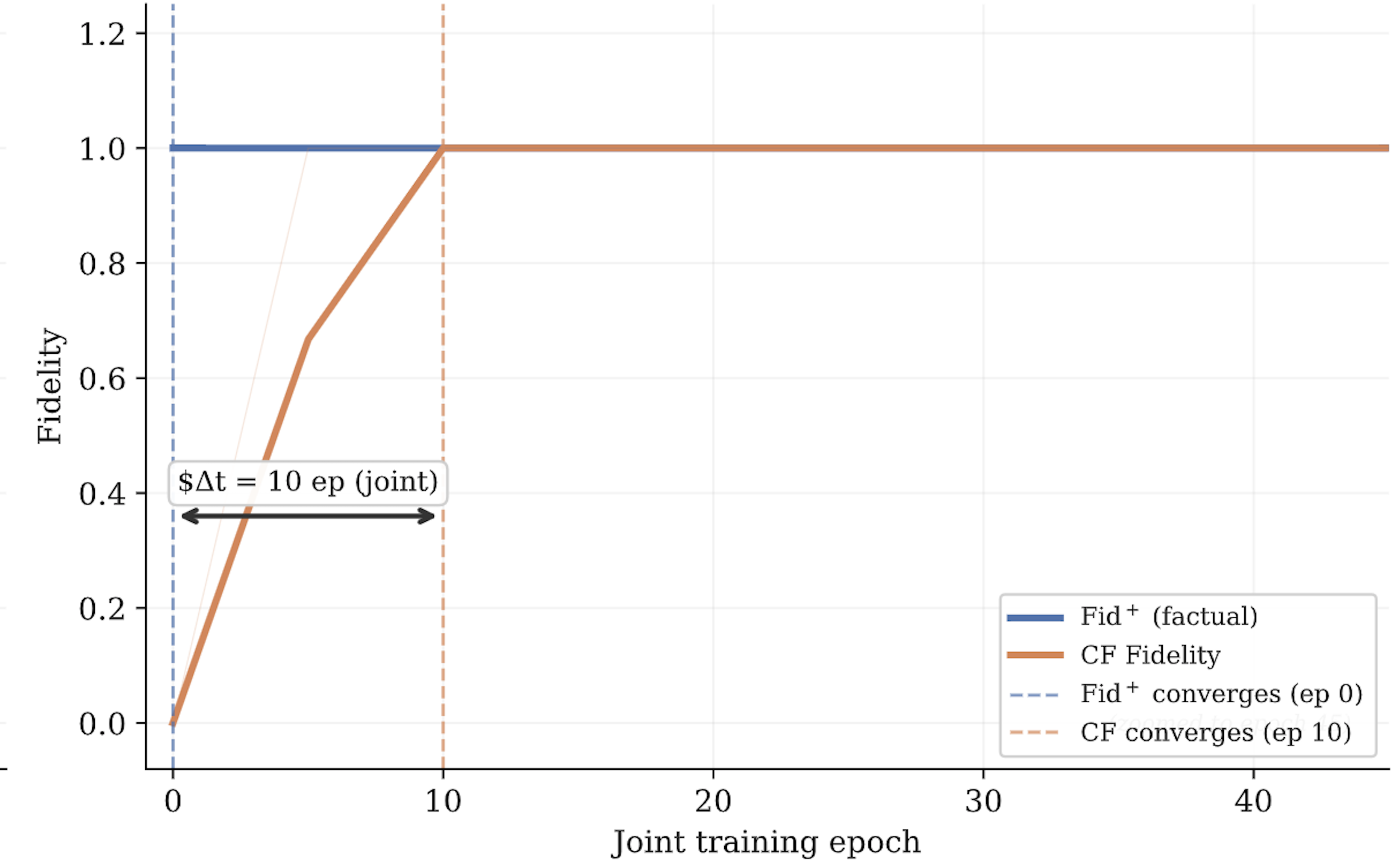}
  \caption{Further empirical validation of Theorem~\ref{thm:phase_ordering}. Both generators trained simultaneously on the same frozen encoder. $\mathrm{Fid}^+$ converges at epoch 0; CF Fidelity converges at epoch 10. The staircase arises without explicit phase separation, driven purely by the spectral gap $\lambda_f > \lambda_{cf}$ identified in Theorem~\ref{thm:phase_ordering}.
  }
  \label{fig:joint_training}
\end{figure}

\paragraph{Staged training dynamics.}
Figure~\ref{fig:theorem5} shows the complete training timeline. During Stage 0 (grey), encoder test accuracy rises monotonically from $0.50$ to $1.00$; generators are inactive throughout (orbit radius identically zero, bottom panel).  $\mathrm{Fid}^-$ quickly increases because the encoder already separates the two classes almost perfectly, so the factual generators satisfy the margin constraint within the first epoch. In Phase 2, CF Fidelity rises to $1.000$. The CF generators converge rapidly because the latent space is, by this point, highly organized. The bottom panel further confirms Theorem~\ref{thm:proximity_bound}, showing that the factual orbit radius contracts over Phase 1 as generators converge to the minimum-norm orbit satisfying the margin constraint, while the CF orbit radius grows during Phase 2 as counterfactual generators learn to traverse the decision boundary.

\paragraph{Joint-training ablation.}
Figure~\ref{fig:joint_training} validates the curvature ordering of Theorem~\ref{thm:phase_ordering} without any explicit phase separation. When both generator sets are trained simultaneously from the same frozen encoder, $\mathrm{Fid}^-$ converges at epoch 0 while CF Fidelity does not cross $0.85$ until epoch 10. The ordering is not imposed by the training protocol but arises naturally from the spectral gap as the measured Hessian curvatures are $\lambda_f = 1086$ and $\lambda_{cf} = 475$, confirming the
inequality $\lambda_f > \lambda_{cf}$ predicted by Theorem~\ref{thm:phase_ordering}. We note that joint training is acceptable in this ablation precisely because $\Delta = \lambda_f - \lambda_{cf}$ is moderate; as discussed in Section~\ref{sec:spectral_training}, when $\Delta$ is large the cross-subspace interference term (Equation~\ref{eq:interference}) becomes non-negligible, and explicit phase separation is necessary to avoid degraded CF convergence.

\subsection{Theorem~\ref{thm:sparsity}: Generator Diagnostic Details}
\label{Appdx:sparsity_validation}

\paragraph{Generator norm concentration.}
After training with the winner-take-all entropy loss and hard Gumbel-Softmax masking (applied after epoch 40), for BA-2Motifs, generator $A_0$ achieves Frobenius norm $\|A_0\|_F = 0.2447$ while all remaining generators have norm $\approx 0$. The coefficient network correspondingly concentrates all magnitude on $A_0$ (mean coefficient $13.56$, maximum $16.04$ across test samples), with the hard mask enforcing the one-hot selection that Theorem~\ref{thm:sparsity} identifies as the minimum-$\ell_2$-norm solution.

For MUTAG, generator $A_0$ achieves Frobenius norm $\|A_0\|_F = 0.1046$ while all remaining generators have norm $\approx 0$. The coefficient network correspondingly concentrates all magnitude on $A_0$ (mean coefficient $12.54$, maximum $14.12$ across test samples).

For NCI1, generator $A_0$ achieves Frobenius norm $\|A_0\|_F = 0.0348$ while all remaining generators have norm $\approx 0$. The coefficient network correspondingly concentrates all magnitude on $A_0$ (mean coefficient $135.6$, maximum $160.4$ across test samples).

For PROTEINS, generator $A_0$ achieves Frobenius norm $\|A_0\|_F = 0.1657$ while all remaining generators have norm $\approx 0$. The coefficient network correspondingly concentrates all magnitude on $A_0$ (mean coefficient $2.32$, maximum $7.62$ across test samples).

For AIDS, generator $A_0$ achieves Frobenius norm $\|A_0\|_F = 0.1074.$ while all remaining generators have norm $\approx 0$. The coefficient network correspondingly concentrates all magnitude on $A_0$ (mean coefficient $9.60$, maximum $29.81$ across test samples).

\paragraph{Top-1 sparsity test.}
As an independent verification, we evaluate CF Fidelity using only the top-ranked generator (zeroing all others) across all test samples. CF Fidelity $= 1.000$ is achieved with this single generator alone, directly confirming that one Lie algebra direction is both necessary and sufficient to characterize the full decision boundary crossing. Table~\ref{tab:top1_sparsity} reports top-1 sparsity scores across all benchmark datasets. Generator selection statistics confirm that the winner-take-all mechanism converges to a dominant generator ($\geq 75\%$ selection rate for $k^*$ across datasets), consistent with Theorem~\ref{thm:sparsity}.

\section{Linearized Gradient Flow}
\label{Appdx: linear gradient flow}
\paragraph{Linearized Gradient Flow}

Consider gradient flow near a critical point $\theta^*$:

\[
\dot{\theta} = -\nabla \mathcal{L}(\theta).
\]

Let $\delta\theta = \theta - \theta^*$.  
Linearizing around $\theta^*$ yields:

\[
\dot{\delta\theta}
=
- H \delta\theta,
\quad
H = \nabla^2 \mathcal{L}(\theta^*).
\]

Thus local training dynamics are governed by a linear ODE.

\paragraph{Block Decomposition via Symmetry}

From symmetry invariance, the Hessian commutes with the group action:

\[
H \rho(g) = \rho(g) H.
\]

By Schur’s lemma, $H$ decomposes over isotypic components:

\[
\Theta = \bigoplus_{\lambda \in \widehat{G}} V_\lambda,
\quad
H = \bigoplus_{\lambda} H_\lambda,
\]

where $H_\lambda$ is the restriction of $H$ to $V_\lambda$.

Each symmetry sector evolves independently:

\[
\dot{\delta\theta}_\lambda
=
- H_\lambda \delta\theta_\lambda.
\]

\paragraph{Spectral Solution}

Let the eigenvalues of $H_\lambda$ be:

\[
0 < \lambda_1^\lambda \le \lambda_2^\lambda \le \cdots.
\]

Diagonalizing:

\[
H_\lambda = Q_\lambda \Lambda_\lambda Q_\lambda^\top,
\]

the solution is:

\[
\delta\theta_\lambda(t)
=
e^{-H_\lambda t}
\delta\theta_\lambda(0).
\]

In eigenbasis coordinates:

\[
\delta\theta_{\lambda,i}(t)
=
e^{-\lambda_i^\lambda t}
\delta\theta_{\lambda,i}(0).
\]

Thus each eigenmode decays exponentially.

\paragraph{Dominant Decay Rate}

The slowest decaying mode in $V_\lambda$ corresponds to the smallest eigenvalue:

\[
\lambda_{\min}(H_\lambda).
\]

Hence asymptotically:

\[
\|\delta\theta_\lambda(t)\|
\sim
e^{-\lambda_{\min}(H_\lambda)t}.
\]

This defines the characteristic timescale:

\[
\tau_\lambda
=
\frac{1}{\lambda_{\min}(H_\lambda)}.
\]

\paragraph{Curvature Interpretation}

The Hessian measures local curvature of the loss surface:

\[
\mathcal{L}(\theta^* + v)
\approx
\mathcal{L}(\theta^*)
+
\frac{1}{2} v^\top H v.
\]

Large eigenvalues correspond to steep curvature directions.
Small eigenvalues correspond to flat directions.

Steeper curvature induces faster exponential contraction under gradient flow.

\paragraph{Hierarchical Symmetry Learning}

Suppose two symmetry sectors exist:

\[
V_{\mathrm{local}},
\quad
V_{\mathrm{global}}.
\]

If their minimal eigenvalues satisfy:

\[
\lambda_{\mathrm{local}}
\gg
\lambda_{\mathrm{global}},
\]

then:

\[
\tau_{\mathrm{local}}
=
\frac{1}{\lambda_{\mathrm{local}}}
\ll
\frac{1}{\lambda_{\mathrm{global}}}
=
\tau_{\mathrm{global}}.
\]

This means that local symmetry-breaking modes decay rapidly, while global symmetry-breaking modes decay slowly.

The system first contracts toward the subspace
$\Theta^{G_{\mathrm{local}}}$,
and only later toward
$\Theta^{G_{\mathrm{global}}}$.

\paragraph{Spectral Gap Interpretation}

Define the spectral gap between sectors:

\[
\Delta
=
\lambda_{\mathrm{local}}
-
\lambda_{\mathrm{global}}.
\]

If $\Delta$ is large, contraction occurs in separated stages.

This multi-timescale decay produces the observed ``staircase'' symmetry learning:

\[
\Theta
\longrightarrow
\Theta^{G_{\mathrm{local}}}
\longrightarrow
\Theta^{G_{\mathrm{global}}}.
\]

Spectral separation of Hessian eigenvalues therefore directly explains hierarchical symmetry emergence.

\section{Extending GLIDE to Multi-Class Setting}
\label{Appdx: multi-class}

All five benchmarks we provide are for binary classification, matching the baseline literature. The one-dimensional-complement assumption (dim $\mathfrak{m}_z= 1$, Thm. 4 proof, Appendix F.6, Step 1) is specific to binary classification, where the decision boundary is a single co-dimension-1 hypersurface with one transverse direction. For K-classes, a boundary point generically has up to K-1 independent transverse directions, therefore, $\mathfrak{m}_z$ would generically become (K-1)-dimensional, and Theorem 4's single-generator conclusion needs a per-target-class rule instead. However, not all of our results depend on the binary setting. The Proposition \ref{thm:reductive} and Theorem~\ref{thm:phase_ordering}'s spectral curvature argument Proposition~\ref{prop:lie-stabilizer} (with a per-target margin) and Theorem~\ref{thm:sparsity} specifically require revisiting. This is a promising direction for extending our work.

\section{Guarantees and Bounds on Continuity and Differentiability}
\label{Appdx: continuity and diffy}

\paragraph{On real-analytic ($C^\omega$) smoothness.} The Lie-algebraic action via the matrix exponential $\exp(X) = \sum_{k=0}^{\infty} \frac{X^k}{k!}$ does not merely provide $C^1$ or $C^k$ differentiability, rather it is real-analytic ($C^\omega$) over the matrix Lie algebra $\mathfrak{g} \subset \mathbb{R}^{d \times d}$. Because $g(t) = \exp(t X)$ is $C^\omega$, the mapping $(X, z) \mapsto \exp(X) z$ is infinitely differentiable ($C^\infty$) with respect to both the generator coefficients in $X$ and the latent embedding $z$. Unlike $L_0$ graph masking, prototype sampling, or Gumbel-Softmax with Straight-Through Estimators (STEs) which introduce biased or non-existent higher-order gradients, the matrix exponential provides smooth, unbiased gradient flow across the entire latent space $\mathcal{Z}$.

\paragraph{Boundary crossings.}
Flow maps are $C^\infty$, so the set $\mathcal{O}_{\hat{y}}(z)$ is a smooth $C^\infty$ submanifold near $z$ under the conditions of Theorem~\ref{thm:foliation}(ii). For a linear head, a flow $\alpha\mapsto\exp(\alpha B)z$ crosses the decision boundary transversally at $z^*$ if and only if $w^\top Bz^*\neq0$, which can be checked directly.

\paragraph{Quantitative Continuity and Perturbation Bounds.}

The latent displacement is bounded by the operator norm of the generator: $\Vert{} \exp(X) z - z \Vert{}_2 \le \Vert{} z \Vert{}_2 \left(e^{\Vert{} X \Vert{}_2} - 1 \right)$.

For small generator norms $\Vert{}X\Vert{}_2 \le M$, this yields a Lipschitz continuity guarantee: $\Vert{}\exp(X) z - z\Vert{}_2 \le \Vert{}z\Vert{}_2 \cdot M \cdot e^M$.

This bound proves that the continuous mapping cannot produce discontinuous jump artifacts in latent space.

\paragraph{A note on Auto-Diffing.}

We would like to remark that auto-diffing does not invalidate or degrade the theoretical guarantees. Modern deep learning frameworks (e.g., PyTorch’s torch.matrix\_exp) compute $\exp(X)$ using the Higham Scaling-and-Squaring Algorithm with Padé Approximation:
$\exp(X) \approx \left[ P_p\left(2^{-s}X\right) Q_p\left(2^{-s}X\right)^{-1} \right]^{2^s},$
where $P_p$ and $Q_p$ are matrix polynomials of order $p$ (typically $p=13$).

From a theoretical and numerical perspective, empirical automatic differentiation through the matrix exponential fully preserves theoretical reliability across differentiability, gradient evaluation, and numerical stability. Theoretically, the matrix exponential $\exp(X) = \sum_{k=0}^{\infty} \frac{X^k}{k!}$ is real-analytic ($C^\infty$). Empirical implementations evaluate this via a rational Padé approximation $P_p(X) Q_p(X)^{-1}$, which guarantees identical $C^\infty$ smoothness across the entire domain provided $Q_p$ remains invertible. Regarding gradient computation, algorithmic differentiation through the scaling-and-squaring graph evaluates the true analytical Fréchet derivative $d\exp_X(V) = \int_0^1 e^{(1-t)X} V e^{tX} \, dt$ exactly up to machine precision ($\approx 10^{-15}$). Finally, while theoretical conditioning depends on the operator norm $\Vert{}X\Vert{}_2$, the empirical implementation maintains stability by dynamically scaling the generator via a factor $2^{-s}$ such that $\Vert{}2^{-s}X\Vert{}_2 < 1$, effectively preventing gradient explosion or vanishing during repeated matrix powering.

\section{Computer Resources}
\label{Appdx: exp setup}

All experiments were implemented using \texttt{PyTorch Geometric} and run on either CPU or NVIDIA H200 GPUs. All datasets run through the full GLIDE pipeline (Phase 0 $\rightarrow$ Phase 1 Factual $\rightarrow$ Phase 2 Counterfactual) with a single run taking approximately 10 minutes. We run over 10 random seeds, compiling to a total of $8-9$ hours.

\end{document}